\PassOptionsToPackage{table}{xcolor}
\documentclass[letterpaper, 10 pt, conference]{ieeeconf}
\usepackage[T1]{fontenc}
\usepackage[protrusion=true,expansion=true,final]{microtype}
\usepackage{cite}
\usepackage{amssymb,amsfonts}
\makeatletter
\let\NAT@parse\undefined
\makeatother
\usepackage{graphicx}
\usepackage{textcomp}
\usepackage{amsmath}
\usepackage{pifont}
\usepackage{tikz}
\usepackage{mathtools}
\usepackage[caption=false,font=footnotesize]{subfig}
\usepackage{algorithm}
\usepackage{soul}
\usepackage{booktabs}
\usepackage{threeparttable}
\usepackage{multirow}
\usepackage{xstring}
\usepackage{hhline}
\usepackage{siunitx}
\usepackage{comment}
\usepackage{xspace}
\usepackage{xcolor}
\usepackage{tikz}
\usepackage{stfloats}
\usepackage{placeins}
\usepackage{hyperref}
\hypersetup{
    colorlinks=false,
    citebordercolor={0 1 0}, 
    linkbordercolor={1 0 0}, 
    urlbordercolor={0 0 1},  
    pdfborder={0 0 1},
    pdftitle={DUAL-Fusion: A Deep UWB-IMU Adaptive Learning Framework for Robust Indoor Positioning},
    pdfauthor={Myeongwoo Jeong, Jinwoo Jeon, Hyun Myung},
    pdfpagemode=UseNone,
}

\usepackage[nameinlink,capitalize]{cleveref}

\makeatletter
\let\DFoldthebibliography\thebibliography
\renewcommand{\thebibliography}[1]{\DFoldthebibliography{#1}%
  \setlength{\itemsep}{0pt}\setlength{\parsep}{0pt}\setlength{\topsep}{0pt}%
  \setlength{\partopsep}{0pt}\setlength{\labelsep}{0.4em}%
  \linespread{0.96}\selectfont}
\makeatother

\newcommand{\methodname}{DUAL-Fusion\xspace}

\crefformat{section}{\S#2#1#3} 
\crefformat{subsection}{\S#2#1#3}
\crefformat{subsubsection}{\S#2#1#3}
\crefname{figure}{Fig.}{Figs.}
\Crefname{figure}{Fig.}{Figs.}
\crefname{table}{Table}{Tables}
\Crefname{table}{Table}{Tables}
\crefname{equation}{Eq.}{Eqs.}
\Crefname{equation}{Eq.}{Eqs.}
\crefname{algorithm}{Alg.}{Algs.}
\Crefname{algorithm}{Alg.}{Algs.}

\newcommand{\xmark}{\texttimes}

\floatname{algorithm}{Procedure}

\definecolor{rvc}{RGB}{0, 0, 0}
\definecolor{grn}{RGB}{0, 0, 0}
\colorlet{red}{black}
\definecolor{refrev}{RGB}{0, 0, 0}
\definecolor{datarev}{RGB}{0, 0, 0}   
\definecolor{suyong}{RGB}{0, 255, 0}
\definecolor{comment}{RGB}{0, 0, 0}
\definecolor{cv2}{RGB}{0, 0, 0}
\definecolor{qw}{RGB}{0, 0, 0}
\definecolor{qwr}{RGB}{0, 0, 0}
\definecolor{qwe}{RGB}{0, 0, 0}
\newcommand\symrev[1]{\textcolor{rvc}{#1}}
\newcommand\refrev[1]{\textcolor{refrev}{#1}}
\newcommand\datarev[1]{\textcolor{datarev}{#1}}

\sethlcolor{lightgray}

\usepackage{graphics}           
\usepackage{times}              
\usepackage{amsmath}            
\usepackage{amssymb}            
\usepackage{graphicx}
\usepackage{algorithm}
\usepackage[noend]{algpseudocode}
\usepackage{booktabs}
\usepackage{color}
\usepackage{multirow}
\usepackage{rotating}
\usepackage{cite}
\definecolor{instructioncolor}{rgb}{.5,.5,.5}

\def\figref#1{Fig.~\ref{#1}}
\def\tabref#1{Table~\ref{#1}}

\newcommand{\rom}[1]{\uppercase\expandafter{\romannumeral #1\relax}}

\makeatletter
\usepackage{xspace}
\DeclareRobustCommand\onedot{\futurelet\@let@token\@onedot}
\def\@onedot{\ifx\@let@token.\else.\null\fi\xspace}

\makeatother

\usepackage{array}
\newcolumntype{L}[1]{>{\raggedright\let\newline\\\arraybackslash\hspace{0pt}}m{#1}}
\newcolumntype{C}[1]{>{\centering\let\newline\\\arraybackslash\hspace{0pt}}m{#1}}
\newcolumntype{R}[1]{>{\raggedleft\let\newline\\\arraybackslash\hspace{0pt}}m{#1}}

\makeatletter
\DeclareRobustCommand{\iscircle}{\mathord{\mathpalette\is@circle\relax}}
\newcommand\is@circle[2]{%
  \begingroup
  \sbox\z@{\raisebox{\depth}{$\m@th#1\bigcirc$}}%
  \sbox\tw@{$#1\square$}%
  \resizebox{!}{\ht\tw@}{\usebox{\z@}}%
  \endgroup
}
\makeatother

\makeatletter
\def\subsection{\@startsection{subsection}{2}{\z@}{0.8ex plus 0.6ex minus 0.4ex}%
{0.6ex plus .4ex minus 0ex}{\normalfont\normalsize\itshape}}%
\makeatother
\IEEEoverridecommandlockouts
\title{
    \LARGE \bf 
    \methodname: A Deep UWB-IMU Adaptive Learning Framework for Robust Indoor Positioning
}

\author{Myeongwoo Jeong$^{1}$, Jinwoo Jeon$^{1}$, \textit{Student Member, IEEE},
and Hyun Myung$^{*}$, \textit{Senior Member, IEEE}
\thanks{$^{1}$Myeongwoo Jeong and Jinwoo Jeon are with School of Electrical
Engineering, Korea Advanced Institute of Science and Technology (KAIST), Daejeon,
Republic of Korea \texttt{\{wjdauddn147, zinuok\}@kaist.ac.kr}}
\thanks{$^{*}$Corresponding author: Prof. Hyun Myung is with School of Electrical
Engineering at KAIST \texttt{hmyung@kaist.ac.kr}}
\thanks{This work has been submitted to the IEEE for possible publication. Copyright may
be transferred without notice, after which this version may no longer be accessible.}
}

\begin{document}
\bstctlcite{IEEEexample:BSTcontrol}
\maketitle
\thispagestyle{empty}
\pagestyle{empty}



\begin{abstract}

    The fusion of ultra-wideband~(UWB) and inertial measurement unit~(IMU) sensors is widely adopted for indoor localization in GPS-denied environments\textcolor{red}{, but in cluttered spaces UWB measurements are often corrupted by non-line-of-sight propagation and multipath.
    Conventional estimators reject or downweight corrupted measurements, discarding recoverable geometric information, whereas learning-based correction modules act as open-loop preprocessors that ignore the posterior state used for fusion.
    We propose \textit{\methodname}, a posterior-aware UWB-IMU localization framework in which RF-Plus, a rectified-flow module, corrects corrupted UWB measurements and predicts their uncertainty; a square-root invariant extended Kalman filter with fixed-lag smoothing fuses them, and the smoothed trajectory is fed back to guide subsequent correction, closing the estimator-generator loop.}
    Experiments on \textcolor{red}{two public quadrotor datasets} show that \methodname{} achieves the lowest trajectory error among all compared baselines \textcolor{red}{in most cases} under severe UWB measurement corruption, reducing it by \textcolor{red}{$43.7\%$ and $44.1\%$} relative to the strongest \textcolor{red}{uncorrected} baseline.

\end{abstract}

\section{Introduction}

Reliable localization is fundamental for autonomous robots in GPS-denied environments such as warehouses and indoor inspection sites~\cite{zafari2019survey}. An inertial measurement unit~(IMU) provides high-rate motion information, but pure inertial integration drifts unboundedly~\cite{li2013high}, so indoor systems often complement it with ultra-wideband~(UWB) anchors that provide absolute geometric constraints.

UWB anchors provide these constraints through distance or time-difference-of-arrival~(TDoA) measurements~\cite{hol2009ultra}. However, cluttered indoor environments induce non-line-of-sight~(NLOS) propagation and multipath, so signals arrive via indirect paths~\cite{wang2023survey, zhao2024util, zhao2022placement}. The resulting errors are structured and non-Gaussian: reflected paths shift \textcolor{grn}{the measured range or TDoA} in a consistent direction over consecutive frames, and this geometry-dependent bias cannot be captured by a stationary Gaussian model or a fixed threshold. Conventional filters thus remain vulnerable, and downweighting or rejecting the biases also discards recoverable geometric information, especially when many anchors are affected.

To overcome the limitations of stationary noise modeling and heuristic residual handling, learning-based methods have been introduced using attention mechanisms~\cite{tang2024}, graph neural networks~(GNNs)~\cite{yang2025, he2024multi}, or temporal models~\cite{yang2022robust}, etc. 
However, existing approaches often follow an open-loop \symrev{correction design}, where \symrev{corrected measurements} or tag positions are predicted independently of the state estimator.
This separation prevents the \symrev{correction model} from exploiting the posterior state into which its outputs are subsequently fused~\cite{tang2024, yang2025}.
\looseness=-1 Without such posterior context, a UWB measurement residual becomes ambiguous because it can reflect either multipath-induced measurement bias or the robot's actual motion.

\begin{figure}[!t]
    \centering
    \subfloat[Conventional method]{
        \includegraphics[width=0.77\columnwidth]{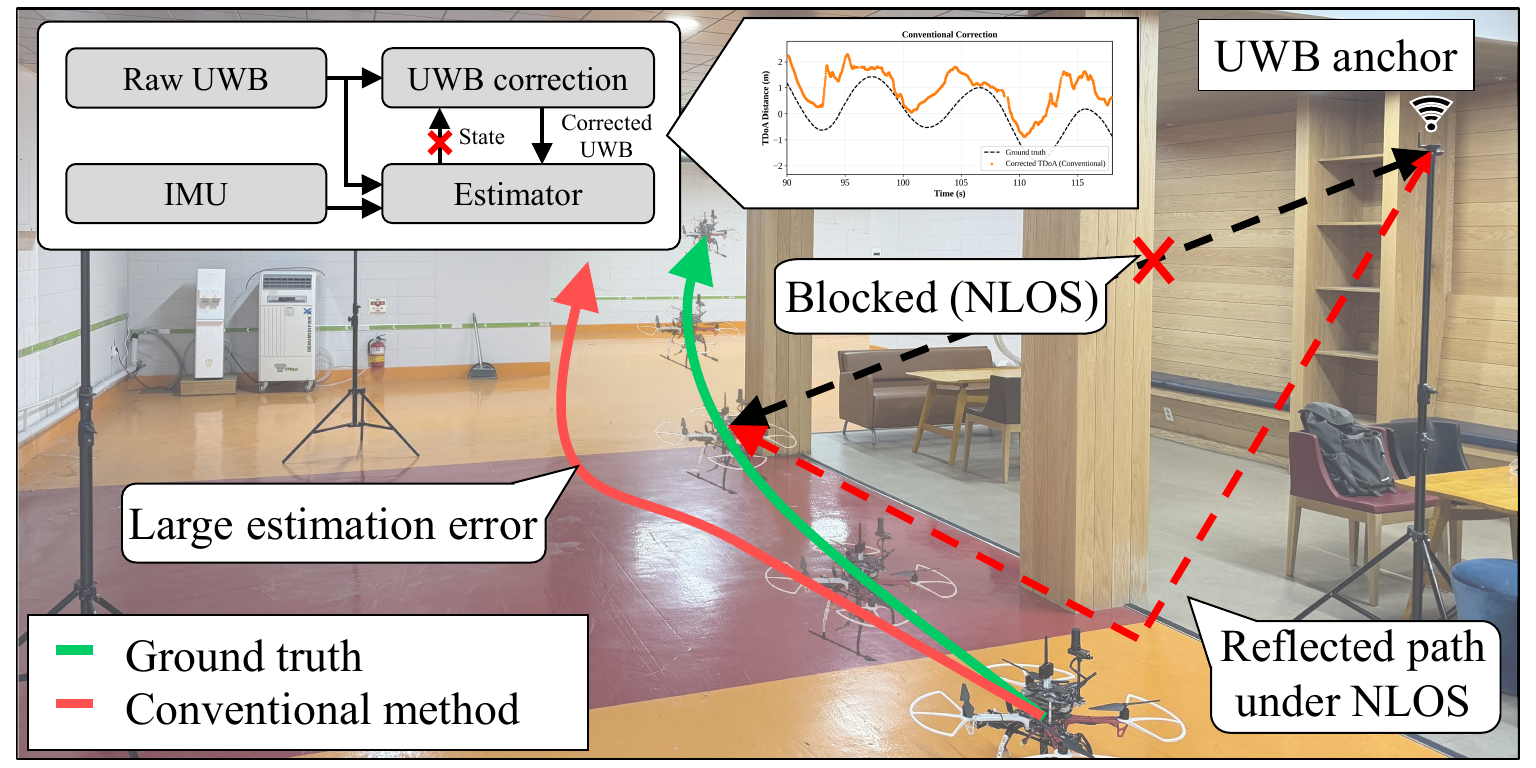}
        \label{fig:intro_concept_conventional}
    }\\
    \subfloat[\methodname]{
        \includegraphics[width=0.77\columnwidth]{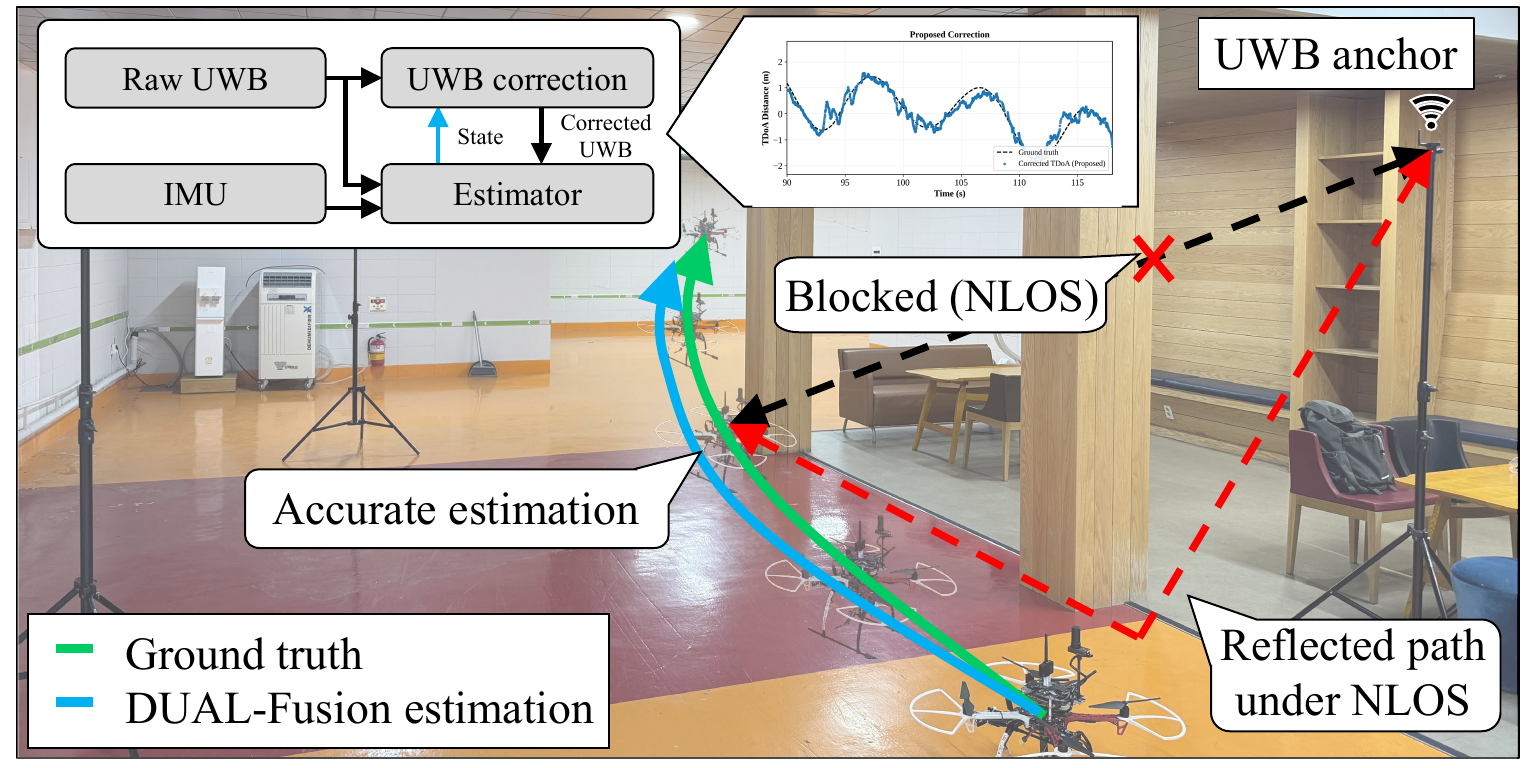}
        \label{fig:intro_concept_proposed}
    }
    \caption{
        Representative indoor localization scenario using UWB measurements under NLOS propagation and reflected paths.
        The conventional open-loop \symrev{correction method} suffers from large estimation errors because it cannot exploit the robot state from the estimator.
        In contrast, \methodname{} \symrev{corrects corrupted \textcolor{grn}{UWB} measurements} within the state-estimation loop by leveraging the state, resulting in more accurate localization.
    }
    \label{fig:intro_concept}
\end{figure}
To address these limitations under NLOS- and multipath-induced UWB degradation, we introduce \textit{\methodname{}} (\textbf{D}eep \textbf{U}WB-IMU \textbf{A}daptive \textbf{L}earning), a posterior-aware UWB-IMU localization framework that reformulates corrupted \textcolor{grn}{UWB measurement} handling as \symrev{measurement correction via generative transport} within a closed-loop estimator-generator cycle, illustrated in~\figref{fig:intro_concept}.
Its generator, \textit{RF-Plus} (\textbf{R}ectified \textbf{F}low extended for posterior-aware \symrev{correction}), \symrev{corrects corrupted \textcolor{grn}{UWB} measurements} from state-conditioned geometric context; the \symrev{corrected measurements} are fused by a square-root invariant extended Kalman filter~(SR-InEKF)~\symrev{\cite{barrau2017invariant, kaminski1971squareroot}} with fixed-lag smoothing, whose smoothed posterior is fed back to guide subsequent \symrev{correction}. This cycle lets RF-Plus distinguish NLOS-induced bias from motion-induced residuals, keeping trajectory estimation accurate even when \refrev{raw UWB} localization deviates from the true motion.


To summarize, our main contributions are as follows:

\begin{itemize}
    \item
        \textcolor{red}{We propose \methodname{}, a posterior-aware UWB-IMU localization framework that is the first\refrev{, to the best of our knowledge,} to close the loop between deep generative UWB measurement correction and recursive state estimation via fixed-lag-smoothed state feedback.}
    \item
        \textcolor{red}{We introduce RF-Plus, a rectified-flow model that casts correction as generative transport toward geometrically plausible measurements and jointly predicts each corrected value's aleatoric uncertainty for fusion.}
    \item
        Experiments on \textcolor{red}{two public quadrotor datasets} show \methodname{} attains lower trajectory error than \textcolor{red}{the} compared baselines \textcolor{red}{in most cases} under severe NLOS and multipath; \textcolor{red}{it generalizes to unseen static and dynamic obstacles and to unseen anchor constellations}, indicating geometry-conditioned rather than obstacle-specific \symrev{correction}. Code will be released.
        
\end{itemize}


\section{Related Work}

\subsection{UWB-IMU Fusion for Robust Localization}

UWB-based indoor localization is widely adopted for its high ranging accuracy~\symrev{\cite{gezici2005, dardari2009ranging}}. To bound inertial drift, many works fuse UWB ranging with IMU using loosely~\cite{zwirello2013fusion} or tightly coupled pipelines~\cite{fresk2017uwb, jung2022scalable, li2023ctuwb, nguyen2024gptr, nguyen2021rangefocused}, including cooperative multi-robot localization~\cite{choi2025sawaml}, often with invariant filtering on Lie groups for consistency~\cite{oursland2024imuuwbinekf}.
These frameworks localize accurately when UWB measurements remain reliable, but severe indoor NLOS propagation and multipath reflections introduce structured, heavy-tailed biases that violate the standard Gaussian assumptions used in filtering and optimization.

Classical methods mitigate corruption via outlier rejection~\symrev{\cite{dwek2020robust, wang2023survey}}, weighted least-squares~\cite{guvenc2008nlos}, M-estimators~\cite{huber1981}, heavy-tailed noise models~\cite{aravkin2014student}, or trust-region optimization~\cite{jiang2024robust}, etc., but they suppress corrupted measurements rather than \symrev{correct\refrev{ing} them}, discarding recoverable geometric information, especially when many anchors are simultaneously affected by NLOS. This motivates \symrev{correcting corrupted measurements} before fusion rather than only suppressing them.


\subsection{\texorpdfstring{\symrev{Deep Learning for Measurement Correction}}{Deep Learning for Measurement Correction}}

Deep learning has been widely applied to multi-sensor fusion such as visual-inertial and LiDAR-inertial odometry~\cite{clark2017vinet, gao2025ininlio}, where dense, spatially structured observations such as images or point clouds provide rich geometric and semantic cues.
In contrast, UWB measurements are sparse and scalar, and their dominant error is structured NLOS/multipath bias rather than additive noise. The key challenge is thus not only denoising but distinguishing corruption from motion-induced residuals.

\symrev{Recent learning-based UWB \refrev{localization and measurement-correction} methods exploit learned bias models, temporal measurement windows, or graph relations among anchors~\cite{zhao2021bias, tang2024, yang2025, he2024multi, yang2022robust}.}
However, they are typically front-end preprocessors, producing \symrev{corrections} independently of the recursive estimator, so they are not conditioned on its state-dependent geometry and cannot ensure trajectory-consistent \symrev{corrected measurements}. In contrast, we propose \methodname{} that casts corrupted \textcolor{grn}{UWB measurement} handling as \symrev{posterior-aware correction via generative transport}, feeding smoothed trajectory feedback into a transport model to \symrev{correct measurements} before fusion while accounting for the estimator state that will incorporate them.


\section{\methodname{}} \label{sec:method}

\subsection{Notation and State Representation} \label{sec:notation}

The robot navigation state is represented on the $\text{SE}_2(3)$ manifold~\cite{barrau2017invariant}, which maintains a geometrically consistent representation during inertial propagation and UWB \symrev{measurement correction}.
On this basis, the augmented state vector~$\mathbf{x}_t$ at time $t$ is defined as follows:
\begin{equation}
    \mathbf{x}_t
    =
    \left(\boldsymbol{\eta}_t,\mathbf{b}_t\right),\quad
    \boldsymbol{\eta}_t
    =
    \left(\mathbf{R}_t,\mathbf{v}_t,\mathbf{p}_t\right),\quad
    \mathbf{b}_t
    =
    \left(\mathbf{b}_t^g,\mathbf{b}_t^a\right),
\end{equation}
where $\boldsymbol{\eta}_t \in \text{SE}_2(3)$ denotes the navigation state and $\mathbf{b}_t$ denotes the IMU bias. $\mathbf{R}_t \in \text{SO}(3)$ is the orientation, $\mathbf{v}_t \in \mathbb{R}^3$ is the velocity, $\mathbf{p}_t \in \mathbb{R}^3$ is the position, and $\mathbf{b}_t^g$ and $\mathbf{b}_t^a$ are the gyroscope and accelerometer biases, respectively.

We use the following notation for estimates at different stages of the recursive cycle: $(\cdot)_t$ denotes a quantity at discrete time $t$; $(\cdot)_{t|t-1}$ and $(\cdot)_{t|t}$ denote the predicted prior and filtered posterior estimates at time $t$, respectively; and $(\hat{\cdot})^{\mathrm{smooth}}$ denotes a refined state estimated by the fixed-lag Rauch-Tung-Striebel~(RTS) smoother~\cite{rauch1965maximum}.

\textcolor{grn}{A UWB measurement~$z_{ij,t}$ is indexed by~$(i,j)$: for two-way ranging (TWR), the range between tag~$i$ on the robot and anchor~$j$; for TDoA, the range difference (arrival-time difference times propagation speed) between anchors~$i$ and~$j$.}

\begin{figure*}[t]
    \centering
    \includegraphics[width=0.95\textwidth]{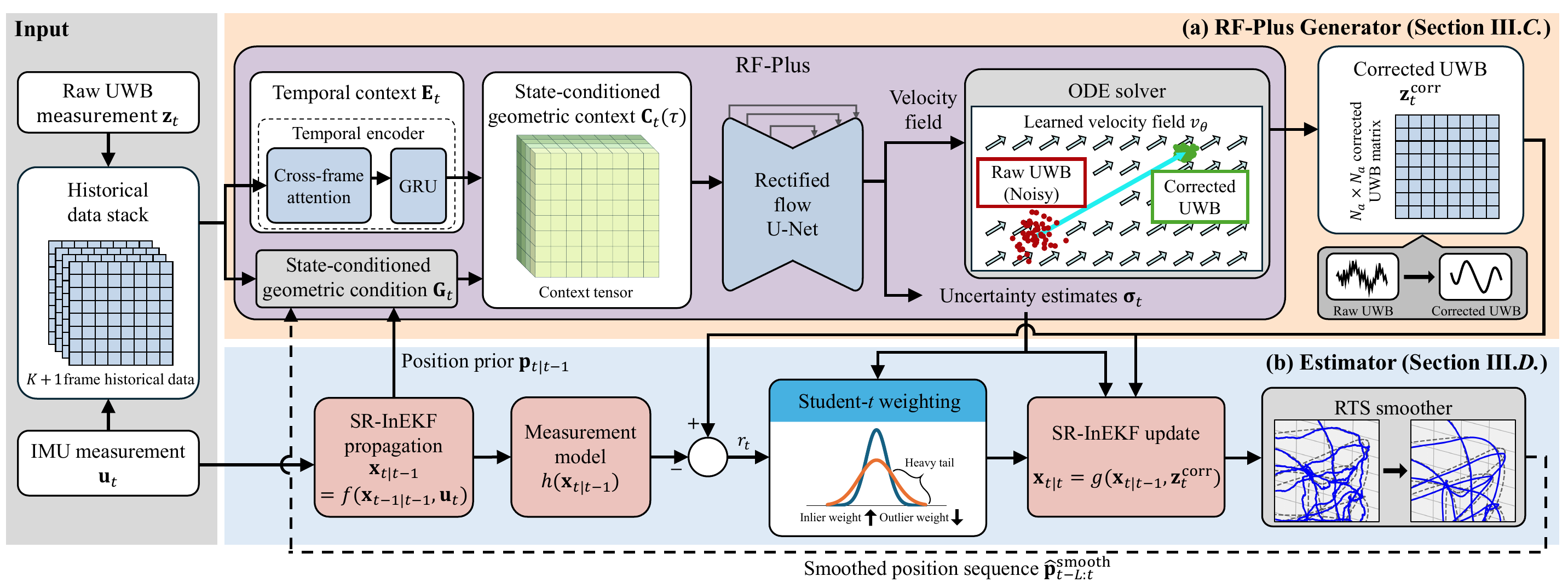}
    \caption{
        The overall architecture of \methodname{}. 
        UWB and IMU inputs are stacked over a temporal window and combined with the smoothed state to form a state-conditioned geometric context. 
        (a)~RF-Plus generator uses this context to \symrev{correct \textcolor{grn}{UWB} measurements} and predict uncertainty,
        while (b)~the SR-InEKF estimator with an RTS~smoother fuses the \symrev{corrected measurements} and feeds refined position estimates back to the \symrev{correction module}.
    }
    \label{fig:framework}
    \vspace{-1em}
\end{figure*}

\subsection{Framework Overview} \label{subsec:overall}

Given the known anchor positions~\symrev{$\{\mathbf{s}_i\}_{i=1}^{N_a}$} ($\mathbf{s}_i \in \mathbb{R}^3$)\refrev{~where $N_a$ denotes the number of anchors}, high-rate IMU measurements, and low-rate raw \textcolor{grn}{UWB} observations degraded by NLOS or multipath, our goal is to \symrev{correct corrupted \textcolor{grn}{UWB} measurements} and fuse them with inertial propagation to estimate the robot trajectory.

\figref{fig:framework} provides an overview of \methodname{}, which operates as a closed-loop cycle between two coupled modules:
    (a)~the RF-Plus generator, which performs \symrev{\textcolor{grn}{UWB} measurement correction via generative transport} and uncertainty prediction from state-conditioned geometric context, and
    (b)~the SR-InEKF estimator with fixed-lag RTS smoothing, which fuses the \symrev{corrected measurements} and feeds the smoothed position sequence back to the generator.
Concretely, one cycle runs in order: the SR-InEKF \refrev{propagates the IMU to form the prior state estimate}; RF-Plus \symrev{corrects the raw \textcolor{grn}{UWB measurements}} using a context combining this prior with the smoothed feedback of previous steps; the SR-InEKF fuses the \symrev{corrected measurements} to update the state; and the RTS smoother refines the recent trajectory to condition the next \symrev{correction}.
By injecting estimator feedback into the \symrev{correction process}, this recursive cycle makes \textcolor{grn}{measurement} \symrev{correction} posterior-aware rather than an isolated preprocessing step, so each \symrev{correction} is guided by the best available estimate of the robot's motion rather than the raw signal alone.

\subsection{\texorpdfstring{\symrev{RF-Plus Generator for Posterior-Aware \textcolor{grn}{UWB Measurement} Correction}}{RF-Plus Generator for Posterior-Aware UWB Measurement Correction}} \label{subsec:rf_plus}

\looseness=-1 RF-Plus is the rectified-flow-based generator of \methodname{}. From raw \textcolor{grn}{UWB} observations~\symrev{$\mathbf{z}_t \in \mathbb{R}^{N_a\times N_a}$}, whose entry $z_{ij,t}$ is \textcolor{grn}{the UWB measurement indexed by~$(i,j)$ (for TWR, rows index tags and columns anchors)} (Section~\ref{sec:notation}), it estimates the \symrev{corrected measurements}~\symrev{$\mathbf{z}_t^{\mathrm{corr}} \in \mathbb{R}^{N_a\times N_a}$} and their uncertainties~\symrev{$\boldsymbol{\sigma}_t \in \mathbb{R}^{N_a\times N_a}$}, with unobserved pairs masked out.

\subsubsection{\texorpdfstring{\symrev{Posterior-Aware \textcolor{grn}{Measurement} Correction Formulation}}{Posterior-Aware Measurement Correction Formulation}} \label{subsubsec:post_form}

Under NLOS or multipath condition, raw \textcolor{grn}{UWB} measurements contain structured ranging bias~\cite{hol2009ultra} that is often non-Gaussian, multimodal, and temporally persistent, making \symrev{direct correction} from the raw observation alone ambiguous.
To resolve this ambiguity, we formulate the \symrev{generative correction process} in a posterior-aware manner as follows:
\begin{equation}
    p(\mathbf{z}_{t}^{\mathrm{corr}} 
        \mid 
    \mathbf{z}_t, \boldsymbol{\psi}_t),
\label{eq:post_form}
\end{equation}
\looseness=-1 where $\boldsymbol{\psi}_t$ denotes the posterior-aware conditioning information that lets RF-Plus \symrev{correct measurements affected by structured, non-Gaussian errors} using context beyond the raw observation.

\subsubsection{\texorpdfstring{\symrev{\textcolor{grn}{Generative} Correction via Rectified Flow}}{Generative Correction via Rectified Flow}}
\label{subsubsec:rect_flow}

To implement the posterior-aware formulation in~\eqref{eq:post_form}, RF-Plus models \symrev{\textcolor{grn}{measurement} correction} as a state-conditioned generative transport. Unlike existing point-estimate methods~\cite{tang2024, yang2025, he2024multi, yang2022robust}, \textcolor{red}{which regress \refrev{a corrected \textcolor{grn}{UWB} measurement or a tag position} from the measurement history and anchor geometry alone}, RF-Plus transports corrupted observations toward geometrically plausible \textcolor{grn}{UWB} measurements \textcolor{red}{under state-conditioned context and predicts the uncertainty of each corrected value}.

For low-latency fusion, RF-Plus adopts conditional flow matching~\cite{lipman2023cfm} with a rectified-flow formulation~\cite{liu2023rectified}. Given a corrupted observation~$\mathbf{z}_0$ (the raw~$\mathbf{z}_t$) and its clean target~$\mathbf{z}_1$, it constructs the interpolation path $\mathbf{z}_\tau = (1-\tau)\mathbf{z}_0 + \tau \mathbf{z}_1$, $\tau \in [0,1]$, where $\tau$ is a normalized transport time: $\tau=0$ yields the corrupted observation, $\tau=1$ the clean target, and intermediate values are \symrev{partially corrected measurements}. \symrev{The trajectory is constrained to be linear, so RF-Plus learns the correction direction that carries each corrupted measurement toward its clean value.}

The transport is governed by the following velocity field: 
\begin{equation}
    v_\theta(\mathbf{z}_\tau,\tau,\mathbf{C}_t(\tau)), 
\label{eq:vel_field}
\end{equation}
where $v_\theta$ is the velocity field with learnable parameters~$\theta$\textcolor{grn}{, implemented as a U-Net (\figref{fig:framework})}, and the posterior-aware conditioning~$\boldsymbol{\psi}_t$ in~\eqref{eq:post_form} enters through the state-conditioned geometric context~$\mathbf{C}_t(\tau)$, detailed next. The transport is supervised by the following conditional flow-matching term:
\begin{equation}
    \mathcal{L}_{FM}(\theta)
    =
    \mathbb{E}
    \left[
    \left\|
    v_\theta(\mathbf{z}_\tau,\tau,\mathbf{C}_t(\tau))
    -
    (\mathbf{z}_1-\mathbf{z}_0)
    \right\|^2
    \right],
\end{equation}
which matches the predicted velocity to the transport direction $(\mathbf{z}_1-\mathbf{z}_0)$, with the expectation over~$\tau$ and training pair~$(\mathbf{z}_0,\mathbf{z}_1)$.

\symrev{At inference, let $N_{\mathrm{FE}}$ denote the number of forward-Euler transport steps, \refrev{and set} $\Delta\tau=1/N_{\mathrm{FE}}$ and $\tau_\ell=\ell\Delta\tau$. Starting from $\mathbf{z}^{(0)}=\mathbf{z}_0$, the learned mapping is evaluated as:}
{\color{rvc}
\begin{equation}
        \mathbf{v}_\ell
        =v_\theta\!\left(
            \mathbf{z}^{(\ell)},\tau_\ell,\mathbf{C}_t(\tau_\ell)
        \right),\quad
        \mathbf{z}^{(\ell+1)}
        =\mathbf{z}^{(\ell)}+\Delta\tau\,\mathbf{v}_\ell,
\end{equation}
}%
\noindent \symrev{for $\ell=0,\ldots,N_{\mathrm{FE}}-1$. The terminal output~$\mathbf{z}^{N_{\mathrm{FE}}}$ is taken as the corrected measurement~$\mathbf{z}_t^{\mathrm{corr}}$. The number of transport steps can therefore be selected to meet the \textcolor{grn}{UWB} update-time budget; its experimental setting is reported in Section~\ref{sec:exp}.}

RF-Plus also predicts the aleatoric uncertainty~$\boldsymbol{\sigma}_t$ as standard deviations; the variances of the observed pairs populate the diagonal covariance~$\boldsymbol{\Sigma}_{z,t}$ used in fusion (Section~\ref{subsec:smoothing})~\cite{aravkin2014student}.
RF-Plus is trained end-to-end with the following heteroscedastic negative log-likelihood, the full objective that extends~$\mathcal{L}_{FM}$ by weighting the flow-matching residual with the predicted per-pair variance, thereby learning the aleatoric uncertainty jointly with the velocity field without explicit uncertainty labels:
\begin{equation}
    \mathcal{L}(\theta)
    =
    \mathbb{E}\Big[
    \sum_{(i,j)}
    \tfrac{1}{2} e^{-s_{ij,t}}
    \big(v_{\theta,ij}-(\mathbf{z}_1-\mathbf{z}_0)_{ij}\big)^2
    +
    \tfrac{1}{2} s_{ij,t}
    \Big],
\label{eq:het_loss}
\end{equation}
where $s_{ij,t}=\log\sigma_{ij,t}^2$ denotes the predicted log-variance, $v_{\theta,ij}$ the $(i,j)$ pair component of the predicted velocity field, and the sum runs over observed \textcolor{grn}{pairs}.
This objective reduces to~$\mathcal{L}_{FM}$ when the predicted log-variance is uniform.
\textcolor{grn}{Pairs} whose transport residual remains large are therefore assigned with high predicted variances, which the estimator later uses to downweight their \symrev{corrected measurements}.

\subsubsection{State-Conditioned Geometric Condition and Context} \label{subsubsec:context}

The context~$\mathbf{C}_t(\tau)$ in~\eqref{eq:vel_field} provides the posterior-aware conditioning and is constructed as:
{\color{rvc}
\begin{equation}
        \mathbf{C}_t(\tau)
        =\mathrm{Concat}\!\left[
            \mathbf{G}_t,\mathbf{E}_t,\mathbf{z}_\tau,\gamma(\tau)
        \right]
        \in \mathbb{R}^{d_C \times N_a \times N_a},
\end{equation}
}%
\noindent where
{\color{rvc}$d_C=d_G+d_E+d_z+d_\gamma$,}
$\mathbf{G}_t$ denotes the state-conditioned geometric condition, 
$\mathbf{E}_t$ the temporal context,
$\mathbf{z}_\tau$ the current rectified-flow state, 
and $\gamma(\tau)$ the transport-time embedding.

\refrev{Let $K$ denote the number of preceding measurement frames used by the temporal context, so that each correction input spans $K+1$ frames.} \symrev{Let $d_{\mathrm{cur}}$ and $d_{\mathrm{hist}}$ denote the channel widths of the current- and preceding-frame feature blocks, respectively. The geometric condition is the \textcolor{grn}{pairwise} grid
$\mathbf{G}_t \in \mathbb{R}^{d_G \times N_a \times N_a}$, where
$d_G=d_{\mathrm{cur}}+K d_{\mathrm{hist}}$; its entry~$(i,j)$ holds the features of pair~$(i,j)$ over the current frame and the $K$ preceding frames.}

The current-frame \symrev{block} holds the observation mask (whether pair~$(i,j)$ is measured at~$t$), raw measurement~$z_{ij,t}$, reliability score~$q_{ij,t}$, geometric interval~$\mathcal{I}_{ij,t}=[L_{ij,t},H_{ij,t}]$, interpolated IMU~\symrev{$(\tilde{\boldsymbol{\omega}}_t,\tilde{\mathbf{a}}_t)$}, the relative anchor-to-robot vectors~\symrev{$(\mathbf{s}_i-\mathbf{p}_{t|t-1})$ and $(\mathbf{s}_j-\mathbf{p}_{t|t-1})$} \textcolor{grn}{(for TWR, the tag side uses the body-frame tag offset~$\boldsymbol{\ell}_i$ rotated into the world frame, $\mathbf{R}_{t|t-1}\boldsymbol{\ell}_i$)}, and the \symrev{current predicted position~$\mathbf{p}_{t|t-1}$}. Each \symrev{preceding-frame block} holds the same measurement cues (mask, measurement, reliability, interval, IMU) plus its fixed-lag smoothed position~$\hat{\mathbf{p}}_{t-k}^{\mathrm{smooth}}$; these form the smoothed position sequence~\symrev{$\{\hat{\mathbf{p}}_{t-k}^{\mathrm{smooth}}\}_{k=1}^{K}$} fed back from the estimator, while the measurement cues provide short-term temporal history.

\symrev{The interval~$\mathcal{I}_{ij,t}=[L_{ij,t},H_{ij,t}]$ provides a motion-consistency cue. Since each anchor range changes by at most the robot displacement, \textcolor{grn}{a TWR range changes by at most that displacement and a TDoA, their difference, by at most twice \refrev{that amount}; we \refrev{use} $c=1$ for TWR and $c=2$ for TDoA}. Each of the~$K$ preceding frames defines a candidate interval, whose intersection gives:}
\begin{equation}
    \mathcal{I}_{ij,t}
    =
    \bigcap_{k=1}^{K}
    \big[
    z_{ij,t-k} - \textcolor{grn}{c}\|\Delta\mathbf{p}_{t,k}\|,\;
    z_{ij,t-k} + \textcolor{grn}{c}\|\Delta\mathbf{p}_{t,k}\|
    \big],
\end{equation}
where $\Delta\mathbf{p}_{t,k}$ is the displacement between frames~$t-k$ and~$t$. \symrev{An observation outside~$\mathcal{I}_{ij,t}$ is inconsistent with the recent motion and may indicate NLOS or multipath corruption.}

The reliability score~$q_{ij,t}$ complements the geometric interval by measuring temporal consistency: even a measurement within the interval may deviate from its recent history, signaling transient corruption. We quantify this with the following median-and-MAD criterion:
\begin{equation}
    q_{ij,t}
    =
    \exp\left(
    -\frac{|z_{ij,t}-m_{ij,t}|}
    {\beta \left( \mathrm{MAD}_{ij,t} + \epsilon_q \right)}
    \right),
\end{equation}
\noindent where $m_{ij,t}$ and $\mathrm{MAD}_{ij,t}$ are the median and median absolute deviation of recent measurements for pair~$(i,j)$, $\beta$ is a bandwidth parameter, and $\epsilon_q$ a small constant to prevent division by 0.
Temporally consistent measurements obtain $q_{ij,t} \approx 1$ and abrupt deviations receive low confidence, giving RF-Plus explicit evidence of whether an observation agrees with both the recent geometry and its measurement history before \symrev{correction}.


Beyond the explicit condition~$\mathbf{G}_t$, RF-Plus uses a learned temporal context~\symrev{$\mathbf{E}_t \in \mathbb{R}^{d_E \times N_a \times N_a}$} from a temporal encoder that captures higher-order temporal dependencies not sufficiently represented by the explicit features.
\symrev{Let $d_{\mathrm{cue}}$ denote the per-frame width of the measurement cues (mask, measurement, reliability, bounds, and IMU). The temporal encoder takes these cues as a length-$(K+1)$ sequence: a Transformer attends across the frames and a GRU aggregates them into the summary~$\mathbf{E}_t$ passed to the U-Net.}

\symrev{The remaining components are the rectified-flow state~$\mathbf{z}_\tau \in \mathbb{R}^{d_z\times N_a\times N_a}$ (the current point on the correction trajectory) and the transport-time embedding~$\gamma(\tau)\in\mathbb{R}^{d_\gamma\times N_a\times N_a}$, a $d_\gamma$-channel sinusoidal encoding of~$\tau$.}

\subsection{SR-InEKF Estimator for Geometric Fusion and Smoothed-State Feedback} \label{subsec:smoothing}

The SR-InEKF~\symrev{\cite{barrau2017invariant, kaminski1971squareroot}} fuses the \symrev{corrected measurements}~$\mathbf{z}_t^{\mathrm{corr}}$ and uncertainties~$\boldsymbol{\sigma}_t$ with inertial motion. The IMU measurement~$\mathbf{u}_t = (\boldsymbol{\omega}_t, \mathbf{a}_t)$, the gyroscope angular velocity and accelerometer reading, propagates the navigation state~$\boldsymbol{\eta}_t$ on-manifold, while~$\mathbf{z}_t^{\mathrm{corr}}$ provides absolute geometric constraints in the measurement update.

\subsubsection{Uncertainty-Adaptive Geometric Fusion}

In the update, $\mathbf{z}_t^{\mathrm{corr}}$ is compared against the geometric \textcolor{grn}{measurement} model under the prior estimate. For \textcolor{grn}{pair}~$(i,j)$, the measurement function~$h_{ij}(\cdot)$ is:
\begin{equation}
    h_{ij}(\mathbf{x}_t)
    =
    \begin{cases}
    \|\mathbf{p}_t - \mathbf{s}_i\| - \|\mathbf{p}_t - \mathbf{s}_j\|, & \textcolor{grn}{\text{(TDoA)}} \\
    \textcolor{grn}{\|\mathbf{p}_t - \mathbf{s}_j\|,} & \textcolor{grn}{\text{(TWR)}}
    \end{cases}
\label{eq:tdoa_model}
\end{equation}
where $\mathbf{s}_i$ and $\mathbf{s}_j$ denote the positions of anchors~$i$ and~$j$, respectively\textcolor{grn}{, and the tag offset~$\boldsymbol{\ell}_i$ is omitted for brevity}.
Given the prior state estimate~$\mathbf{x}_{t|t-1}$, the \textcolor{grn}{measurement} residual is computed as $\mathbf{r}_t = \mathbf{z}_t^{\mathrm{corr}} - \mathbf{h}(\mathbf{x}_{t|t-1})$, where $\mathbf{h}(\cdot)$ denotes the measurement model stacked over the $N_t$ \textcolor{grn}{pairs} observed at time~$t$, whose entries are $h_{ij}(\cdot)$; the \symrev{corrected measurements}~$\mathbf{z}_t^{\mathrm{corr}}$ are likewise stacked over the same $N_t$ observed pairs, and $\mathbf{r}_t$ denotes the resulting vector of $N_t$ residuals.

\symrev{To account for the uncertainty remaining after correction and downweight geometrically inconsistent corrected measurements, we \refrev{adopt} the residual-dependent precision induced by the multivariate Student-\emph{t} model in~\cite{aravkin2014student}:}
\begin{equation}
    \boldsymbol{\Omega}_t 
    =
    \frac{\nu + N_t}{\nu + \Delta_t^2}
    \boldsymbol{\Sigma}_{z,t}^{-1},
\label{eq:student_t_weight}
\end{equation}
\symrev{where $\boldsymbol{\Sigma}_{z,t}=\mathrm{diag}\big(\sigma^2_{i_1 j_1,t},\ldots,\sigma^2_{i_{N_t} j_{N_t},t}\big) \in \mathbb{R}^{N_t \times N_t}$ collects the RF-Plus-predicted variances in the same \textcolor{grn}{pair} order as~$\mathbf{r}_t$, $\Delta_t^2 = \mathbf{r}_t^\top \boldsymbol{\Sigma}_{z,t}^{-1} \mathbf{r}_t$ is the corresponding squared Mahalanobis distance, and $\nu$ denotes the Student-\emph{t} degrees of freedom.}
This downweights \symrev{corrected measurements that remain uncertain or geometrically inconsistent} while retaining constraints consistent with the predicted geometry.

\symrev{Using the precision weighting matrix~$\boldsymbol{\Omega}_t$, the Kalman gain yields the state correction $\delta\mathbf{x}_t = (\delta\boldsymbol{\eta}_t,\delta\mathbf{b}_t)$, consisting of \refrev{navigation state} and bias increments, via the invariant EKF update~\cite{barrau2017invariant}.}

The correction is applied according to the state geometry as
\symrev{$\boldsymbol{\eta}_{t|t}=\boldsymbol{\eta}_{t|t-1}\oplus\delta\boldsymbol{\eta}_t$ and $\mathbf{b}_{t|t}=\mathbf{b}_{t|t-1}+\delta\mathbf{b}_t$,
where $\oplus$ denotes the standard left-plus update on the navigation state~$\boldsymbol{\eta}_t \in \mathrm{SE}_2(3)$.}

\symrev{The estimator combines the invariant state update~\cite{barrau2017invariant} with square-root covariance propagation~\cite{kaminski1971squareroot}, propagating a covariance factor for numerical stability.}


\subsubsection{Smoothed-State Feedback}

The feedback that conditions RF-Plus must remain temporally stable, since instantaneous self-referential feedback compounds transient estimation noise over \symrev{correction steps}, as in \refrev{learning systems that are stabilized by} a delayed or averaged self-estimate rather than the instantaneous one~\cite{mnih2015human, tarvainen2017mean}. \methodname{} therefore feeds back a fixed-lag RTS-smoothed state~\cite{rauch1965maximum} rather than the instantaneous filter output:
\begin{equation}
    \hat{\mathbf{x}}_{t-L:t}^{\mathrm{smooth}}
    =
    \mathrm{RTS}_{L}\!\left(
    \hat{\mathbf{x}}_{t-L:t-1}^{\mathrm{smooth}},
    \mathbf{x}_{t|t}
    \right),
\end{equation}
\noindent where $\hat{\mathbf{x}}_{t-L:t}^{\mathrm{smooth}}$ denotes the fixed-lag smoothed state sequence $\{\hat{\mathbf{x}}_{t-L}^{\mathrm{smooth}},\hat{\mathbf{x}}_{t-L+1}^{\mathrm{smooth}},\ldots,\hat{\mathbf{x}}_{t}^{\mathrm{smooth}}\}$ obtained by re-smoothing the previous smoothed sequence~$\hat{\mathbf{x}}_{t-L:t-1}^{\mathrm{smooth}}$ together with~$\mathbf{x}_{t|t}$. 
$\mathrm{RTS}_{L}(\cdot)$ denotes fixed-lag RTS smoothing over a window of length~$L$. 
\looseness=-1 Its position components over the \symrev{$K$ preceding frames} form the smoothed position sequence~\symrev{$\{\hat{\mathbf{p}}_{t-k}^{\mathrm{smooth}}\}_{k=1}^{K}$} that enters the state-conditioned geometric context, while the current frame is anchored by the \symrev{predicted position~$\mathbf{p}_{t|t-1}$} and the online SR-InEKF keeps propagating causally from~$\mathbf{x}_{t|t}$. This separation gives the generator stable posterior feedback without disturbing causal filtering.


\section{Experimental Results}
\label{sec:exp}



\begin{table*}[!t]
    \captionsetup{font=footnotesize}
    \centering
    \scriptsize
    \setlength{\tabcolsep}{3pt}
    \renewcommand{\arraystretch}{0.75}
    \caption{
        Localization accuracy comparison across \symrev{estimator-correction combinations} \textcolor{red}{on the UTIL and MILUV datasets} using ATE RMSE (unit: $\mathrm{m}$).
        Gray rows indicate the best \symrev{correction module} for each estimator.
        Best results are shown in \textbf{bold}, and second-best results are \underline{underlined}.
    }
    \label{tab:corr_baselines}
    \color{red}
    \arrayrulecolor{black}
    \resizebox{\ifdim\width>\textwidth\textwidth\else\width\fi}{!}{
\begin{tabular}{ll|cccccc|c|cccccc|c|ccccccccc|c}
\toprule
\multirow{2}{*}{Estimator} & \multirow{2}{*}{Correction} & \multicolumn{6}{c|}{UTIL test set} & \multirow{2}{*}{\shortstack{UTIL test\\\refrev{avg.}}} & \multicolumn{6}{c|}{UTIL dynamic set} & \multirow{2}{*}{\shortstack{UTIL dyn.\\\refrev{avg.}}} & \multicolumn{9}{c|}{MILUV test set} & \multirow{2}{*}{\shortstack{MILUV test\\\refrev{avg.}}} \\
\cmidrule(lr){3-8}\cmidrule(lr){10-15}\cmidrule(lr){17-25}
 &  & T1 & T2 & T3 & T5 & T6 & T8 &  & D1 & D2 & D3 & D4 & D5 & D6 &  & M1 & M2 & M3 & M4 & M5 & M6 & M7 & M8 & M9 &  \\
\midrule
\multirow{4}{*}{ESKF~\cite{oursland2024imuuwbinekf}} & None (Raw measurement) & 0.081 & 0.123 & 0.120 & 0.135 & 0.124 & 0.133 & 0.119 & 0.246 & 0.262 & 0.235 & 0.204 & 0.186 & 0.207 & 0.223 & 0.761 & 0.857 & 1.147 & 0.959 & 0.973 & 0.961 & 0.425 & 0.654 & 0.666 & 0.823  \\
 & + Tang~\textit{et~al.}~\cite{tang2024} & 0.064 & 0.140 & 0.115 & 0.123 & 0.114 & 0.122 & 0.113 & 0.223 & 0.219 & 0.224 & 0.288 & 0.272 & 0.246 & 0.245 & 0.959 & 0.851 & 1.168 & 0.886 & 1.019 & 1.161 & 0.925 & 0.912 & 0.936 & 0.980  \\
 & + Yang~\textit{et~al.}~\cite{yang2025} & 0.079 & 0.121 & 0.161 & 0.123 & 0.156 & 0.144 & 0.131 & 0.278 & 0.293 & 0.269 & 0.211 & 0.196 & 0.218 & 0.244 & 0.711 & 0.925 & 0.909 & 0.859 & 0.984 & 0.747 & 0.679 & 0.870 & 0.802 & 0.832  \\
 & + RF-Plus (ours) & \cellcolor{gray!25}0.050 & \cellcolor{gray!25}0.071 & \cellcolor{gray!25}0.105 & \cellcolor{gray!25}0.075 & \cellcolor{gray!25}0.102 & \cellcolor{gray!25}0.093 & \cellcolor{gray!25}0.083 & \cellcolor{gray!25}0.159 & \cellcolor{gray!25}0.179 & \cellcolor{gray!25}0.191 & \cellcolor{gray!25}0.166 & \cellcolor{gray!25}0.181 & \cellcolor{gray!25}0.155 & \cellcolor{gray!25}0.172 & \cellcolor{gray!25}0.722 & \cellcolor{gray!25}\underline{0.459} & \cellcolor{gray!25}0.792 & \cellcolor{gray!25}0.654 & \cellcolor{gray!25}0.746 & \cellcolor{gray!25}0.901 & \cellcolor{gray!25}0.545 & \cellcolor{gray!25}0.147 & \cellcolor{gray!25}0.658 & \cellcolor{gray!25}0.625  \\
\midrule
\multirow{4}{*}{InEKF~\cite{oursland2024imuuwbinekf}} & None (Raw measurement) & 0.081 & 0.124 & 0.119 & 0.134 & 0.124 & 0.458 & 0.173 & 0.246 & 0.275 & 0.239 & 0.363 & 0.185 & 0.208 & 0.253 & 0.763 & 0.853 & 0.774 & 0.962 & 0.973 & 0.957 & 0.425 & 0.654 & 0.630 & 0.776  \\
 & + Tang~\textit{et~al.}~\cite{tang2024} & 0.230 & 0.302 & 0.152 & 0.166 & 0.256 & 0.289 & 0.233 & 0.224 & 0.219 & 0.225 & 0.308 & 0.271 & 0.246 & 0.249 & 0.933 & 0.870 & 1.193 & 0.882 & 3.351 & 1.137 & 0.902 & 0.919 & 0.936 & 1.236  \\
 & + Yang~\textit{et~al.}~\cite{yang2025} & 0.081 & 0.122 & 0.164 & 0.271 & 0.158 & 0.301 & 0.183 & 0.285 & 0.295 & 0.380 & 0.387 & 0.376 & 0.217 & 0.323 & 0.709 & 0.920 & 0.903 & 0.858 & 0.985 & 0.746 & 0.680 & 0.818 & 0.801 & 0.824  \\
 & + RF-Plus (ours) & \cellcolor{gray!25}0.046 & \cellcolor{gray!25}0.066 & \cellcolor{gray!25}0.107 & \cellcolor{gray!25}0.070 & \cellcolor{gray!25}0.099 & \cellcolor{gray!25}0.094 & \cellcolor{gray!25}0.080 & \cellcolor{gray!25}0.177 & \cellcolor{gray!25}0.187 & \cellcolor{gray!25}0.194 & \cellcolor{gray!25}0.167 & \cellcolor{gray!25}0.188 & \cellcolor{gray!25}0.157 & \cellcolor{gray!25}0.178 & \cellcolor{gray!25}0.616 & \cellcolor{gray!25}0.640 & \cellcolor{gray!25}0.847 & \cellcolor{gray!25}0.628 & \cellcolor{gray!25}0.656 & \cellcolor{gray!25}0.872 & \cellcolor{gray!25}0.512 & \cellcolor{gray!25}\underline{0.145} & \cellcolor{gray!25}0.647 & \cellcolor{gray!25}0.618  \\
\midrule
\multirow{4}{*}{SFUISE~\cite{li2023ctuwb}} & None (Raw measurement) & \datarev{0.134} & \datarev{0.152} & \datarev{0.146} & \datarev{0.140} & \datarev{0.141} & \datarev{0.265} & \datarev{0.163} & \datarev{0.284} & \datarev{0.270} & \datarev{0.241} & \datarev{0.235} & \datarev{0.282} & \datarev{0.241} & \datarev{0.259} & \datarev{0.818} & \datarev{0.823} & \datarev{0.803} & \datarev{0.838} & \datarev{0.834} & \datarev{\textbf{0.540}} & \datarev{0.751} & \datarev{0.367} & \datarev{0.430} & \datarev{0.689}  \\
 & + Tang~\textit{et~al.}~\cite{tang2024} & \datarev{0.129} & \datarev{0.166} & \datarev{0.144} & \datarev{0.138} & \datarev{0.141} & \datarev{0.138} & \datarev{0.143} & \datarev{0.258} & \datarev{0.297} & \datarev{0.204} & \datarev{0.243} & \datarev{0.236} & \datarev{0.228} & \datarev{0.245} & \datarev{0.773} & \datarev{0.687} & \datarev{0.765} & \datarev{0.758} & \datarev{0.905} & \datarev{0.924} & \datarev{0.681} & \datarev{0.724} & \datarev{0.731} & \datarev{0.772}  \\
 & + Yang~\textit{et~al.}~\cite{yang2025} & \datarev{0.130} & \datarev{0.152} & \datarev{0.170} & \datarev{0.137} & \datarev{0.161} & \datarev{0.137} & \datarev{0.148} & \datarev{0.242} & \datarev{0.235} & \datarev{0.218} & \datarev{0.191} & \datarev{0.216} & \datarev{0.233} & \datarev{0.223} & \datarev{\underline{0.577}} & \datarev{1.024} & \datarev{0.853} & \datarev{0.787} & \datarev{0.889} & \datarev{\underline{0.593}} & \datarev{0.568} & \datarev{0.971} & \datarev{0.639} & \datarev{0.767}  \\
 & + RF-Plus (ours) & \cellcolor{gray!25}\datarev{0.121} & \cellcolor{gray!25}\datarev{0.143} & \cellcolor{gray!25}\datarev{0.146} & \cellcolor{gray!25}\datarev{0.130} & \cellcolor{gray!25}\datarev{0.141} & \cellcolor{gray!25}\datarev{0.139} & \cellcolor{gray!25}\datarev{0.137} & \cellcolor{gray!25}\datarev{0.179} & \cellcolor{gray!25}\datarev{0.183} & \cellcolor{gray!25}\datarev{0.186} & \cellcolor{gray!25}\datarev{0.199} & \cellcolor{gray!25}\datarev{0.210} & \cellcolor{gray!25}\datarev{0.192} & \cellcolor{gray!25}\datarev{0.192} & \cellcolor{gray!25}\datarev{0.737} & \cellcolor{gray!25}\datarev{0.787} & \cellcolor{gray!25}\datarev{\underline{0.627}} & \cellcolor{gray!25}\datarev{\underline{0.512}} & \cellcolor{gray!25}\datarev{0.660} & \cellcolor{gray!25}\datarev{0.731} & \cellcolor{gray!25}\datarev{0.584} & \cellcolor{gray!25}\datarev{0.684} & \cellcolor{gray!25}\datarev{0.701} & \cellcolor{gray!25}\datarev{0.669}  \\
\midrule
\multirow{4}{*}{GPTR~\cite{nguyen2024gptr}} & None (Raw measurement) & 0.087 & 0.121 & 0.121 & 0.133 & 0.115 & 0.283 & 0.144 & 0.326 & 0.316 & 0.305 & 0.230 & 0.296 & 0.223 & 0.283 & 0.782 & 0.582 & 1.010 & 0.868 & 0.895 & 0.764 & 0.539 & 0.342 & \underline{0.358} & 0.682  \\
 & + Tang~\textit{et~al.}~\cite{tang2024} & 0.059 & 0.158 & 0.120 & 0.136 & 0.120 & 0.137 & 0.122 & 0.226 & 0.243 & 0.236 & 0.297 & 0.294 & 0.258 & 0.259 & 1.209 & 1.027 & 1.133 & 0.950 & 1.130 & 1.238 & 0.994 & 1.068 & 0.965 & 1.079  \\
 & + Yang~\textit{et~al.}~\cite{yang2025} & 0.080 & 0.127 & 0.180 & 0.126 & 0.171 & 0.150 & 0.139 & 0.277 & 0.276 & 0.276 & 0.208 & 0.224 & 0.246 & 0.251 & 0.776 & 1.214 & 1.063 & 1.021 & 0.958 & 0.784 & 0.728 & 1.126 & 0.896 & 0.952  \\
 & + RF-Plus (ours) & \cellcolor{gray!25}\underline{0.041} & \cellcolor{gray!25}\underline{0.053} & \cellcolor{gray!25}\textbf{0.094} & \cellcolor{gray!25}\underline{0.059} & \cellcolor{gray!25}\underline{0.086} & \cellcolor{gray!25}\underline{0.080} & \cellcolor{gray!25}\underline{0.069} & \cellcolor{gray!25}\textbf{0.139} & \cellcolor{gray!25}\textbf{0.150} & \cellcolor{gray!25}\textbf{0.159} & \cellcolor{gray!25}\textbf{0.141} & \cellcolor{gray!25}\textbf{0.131} & \cellcolor{gray!25}\textbf{0.132} & \cellcolor{gray!25}\textbf{0.142} & \cellcolor{gray!25}0.613 & \cellcolor{gray!25}0.726 & \cellcolor{gray!25}0.693 & \cellcolor{gray!25}0.581 & \cellcolor{gray!25}\textbf{0.405} & \cellcolor{gray!25}0.996 & \cellcolor{gray!25}0.530 & \cellcolor{gray!25}0.246 & \cellcolor{gray!25}0.371 & \cellcolor{gray!25}\underline{0.573}  \\
\midrule
\multirow{3}{*}{SR-InEKF} & None (Raw measurement) & 0.088 & 0.106 & 0.121 & 0.109 & 0.116 & 0.296 & 0.139 & 0.364 & 0.358 & 0.369 & 0.280 & 0.323 & 0.257 & 0.325 & 0.745 & 0.733 & 1.177 & 0.955 & 0.982 & 1.024 & \underline{0.405} & 0.661 & 0.385 & 0.785  \\
 & + Tang~\textit{et~al.}~\cite{tang2024} & 0.068 & 0.150 & 0.125 & 0.135 & 0.118 & 0.160 & 0.126 & 0.330 & 0.362 & 0.263 & 0.290 & 0.277 & 0.246 & 0.295 & 0.890 & 0.849 & 0.912 & 0.862 & 0.998 & 1.018 & 0.809 & 0.896 & 0.865 & 0.900  \\
 & + Yang~\textit{et~al.}~\cite{yang2025} & 0.072 & 0.108 & 0.178 & 0.108 & 0.167 & 0.142 & 0.129 & 0.291 & 0.292 & 0.294 & 0.215 & 0.250 & 0.249 & 0.265 & 0.689 & 0.927 & 0.885 & 0.834 & 0.984 & 0.683 & 0.658 & 0.898 & 0.793 & 0.817  \\
\midrule
\multicolumn{2}{l|}{\methodname{} (ours)} & \cellcolor{gray!25}\textbf{0.039} & \cellcolor{gray!25}\textbf{0.051} & \cellcolor{gray!25}\underline{0.096} & \cellcolor{gray!25}\textbf{0.055} & \cellcolor{gray!25}\textbf{0.085} & \cellcolor{gray!25}\textbf{0.075} & \cellcolor{gray!25}\textbf{0.067} & \cellcolor{gray!25}\underline{0.151} & \cellcolor{gray!25}\underline{0.155} & \cellcolor{gray!25}\underline{0.164} & \cellcolor{gray!25}\underline{0.146} & \cellcolor{gray!25}\underline{0.159} & \cellcolor{gray!25}\underline{0.139} & \cellcolor{gray!25}\underline{0.152} & \cellcolor{gray!25}\textbf{0.396} & \cellcolor{gray!25}\textbf{0.198} & \cellcolor{gray!25}\textbf{0.576} & \cellcolor{gray!25}\textbf{0.344} & \cellcolor{gray!25}\underline{0.469} & \cellcolor{gray!25}0.836 & \cellcolor{gray!25}\textbf{0.295} & \cellcolor{gray!25}\textbf{0.122} & \cellcolor{gray!25}\textbf{0.198} & \cellcolor{gray!25}\textbf{0.381}  \\
\bottomrule
\end{tabular}
}
\vspace{-0.6em}
\end{table*}

\subsection{Dataset and Implementation Details}

We evaluate \methodname{} on the UTIL dataset~\cite{zhao2024util}, a public quadrotor benchmark for UWB-IMU localization in cluttered indoor environments with severe NLOS and multipath. A quadrotor with an IMU and UWB tag flies around known anchors; \textcolor{red}{IMU, TDoA, and Vicon ground truth are logged at about $1\,\mathrm{kHz}$, $450$ events/s, and $200\,\mathrm{Hz}$\refrev{, respectively}. We also evaluate on MILUV~\cite{shalaby2026miluv}, a public multi-UAV benchmark where three quadrotors, each with an IMU and two UWB tags, exchange \refrev{double-sided two-way ranging (DS-TWR)} ranges with six anchors (IMU $200\,\mathrm{Hz}$, ${\sim}15$ range events/s per robot, ground truth $100\,\mathrm{Hz}$).}

\textcolor{red}{\textbf{UTIL.} Constellation \#4 (eight anchors, $7\times8\times3.5\,\mathrm{m}$ arena) provides nine trajectories T1--T9 in three trials with different static-obstacle layouts: one wooden box (T1--T3), one metal box (T4--T6), and one metal and three wooden boxes (T7--T9, the most severe)~\cite{zhao2024util}. RF-Plus is trained on T4, T7, and T9\refrev{,} and evaluated on the remaining six. Trials 4--5 add a \emph{dynamic} obstacle: a metal cabinet is moved by a person during flight and intermittently blocks two anchors~\cite{zhao2024util}; their six trajectories (D1--D6) are used only for evaluation, with all settings unchanged. \textbf{MILUV.} Six anchors surround a $4\times4\times3\,\mathrm{m}^3$ volume in three constellations: spread at varying heights (layouts 0/0b), at a common height (1), and three clusters of two (2/2b). RF-Plus is trained on eight flights of one robot under layouts 0/0b/1 and tested on three flights under 2/2b, each flown by all three robots (M1--M9, $204$--$277\,\mathrm{s}$, ranges $0.9$--$8.4\,\mathrm{m}$), so the test set differs in anchor geometry and, for six trajectories, in vehicle.}

\symrev{\textbf{Implementation-specific parameter values.} For the RF-Plus context in Section~\ref{subsubsec:context}, \refrev{we set} \textcolor{red}{$N_a=8$, $K=9$ ($K+1=10$ frames), $d_{\mathrm{cur}}=20$, $d_{\mathrm{hist}}=14$ ($d_G=146$), $d_{\mathrm{cue}}=11$, $d_E=d_z=1$, $d_\gamma=8$ ($d_C=156$ over an $8\times8$ grid, also used for MILUV with two tags and six anchors, unused entries masked), $\beta=1$, $\epsilon_q=10^{-6}$ (median/MAD over \refrev{the $K$ preceding frames}), and $N_{\mathrm{FE}}=1$ at inference}.}

The estimator is an SR-InEKF with a fixed-lag RTS smoother of length~\refrev{$L=15$ frames ($1.5\,\mathrm{s}$) on UTIL and $L=23$ frames ($2.3\,\mathrm{s}$) on MILUV}. RF-Plus is trained with AdamW (learning rate of~$10^{-3}$), and Student-\emph{t} weighting uses~$\nu=15$ \refrev{on UTIL and $\nu=4$ on MILUV}. The same trained RF-Plus model is used for all evaluation trajectories without trajectory-specific tuning. The complete pipeline (IMU propagation, RF-Plus inference, SR-InEKF correction, and fixed-lag smoothing) runs at \textcolor{red}{$76.7\,\mathrm{ms}$} on average, within the $100\,\mathrm{ms}$ \textcolor{red}{over which measurements are collected to form the channel input}, so \methodname{} operates in real time.

\subsection{Baselines and Evaluation Protocol}

We compare \methodname{} against four UWB-IMU localization estimators: error-state Kalman filter (ESKF)~\cite{oursland2024imuuwbinekf}, invariant extended Kalman filter (InEKF)~\cite{oursland2024imuuwbinekf}, SFUISE~\cite{li2023ctuwb}, and GPTR~\cite{nguyen2024gptr}.
To isolate \symrev{measurement correction} from the estimator, we attach three \symrev{correction modules}, Tang~\textit{et~al.}~\cite{tang2024}, Yang~\textit{et~al.}~\cite{yang2025}, and RF-Plus, to each estimator including \methodname{}, giving 15 \symrev{estimator-correction configurations} \textcolor{red}{and the five uncorrected estimators. Tang~\textit{et~al.} weights recent measurements with a transformer encoder and GRU layers using embedded anchor positions; Yang~\textit{et~al.} applies graph attention over a spatial-temporal heterogeneous graph of anchors, measurements, and tags. Both are open-loop, using only the UWB history and anchor geometry without estimator feedback, and both output a corrected value without an uncertainty estimate, so their corrected measurements are fused by each estimator's standard Gaussian update with a fixed measurement variance}. All modules use the same data split as RF-Plus; the baselines are adapted to \textcolor{red}{the TDoA (UTIL) and range (MILUV)} sequences by changing only their input layers, \refrev{leaving the transformer of Tang~\textit{et~al.}~\cite{tang2024} and the graph attention of Yang~\textit{et~al.}~\cite{yang2025} unchanged}. Performance is measured with the ATE RMSE.


\subsection{Localization Accuracy and Trajectory Consistency}
\begin{table}[!t]
    \captionsetup{font=footnotesize}
    \centering
    \scriptsize
    \setlength{\tabcolsep}{4pt}
    \renewcommand{\arraystretch}{0.75}
    \caption{
        \symrev{\textcolor{red}{UWB} measurement RMSE before \textcolor{red}{(Raw)} and after correction} \textcolor{red}{on UTIL (TDoA) and MILUV (range)}, with respect to the ground truth from the \textcolor{red}{motion-capture} pose and anchor geometry~(unit: $\mathrm{m}$).
        Best results are shown in \textbf{bold}.
    }
    \label{tab:tdoa_rmse}
    \color{red}
    \arrayrulecolor{black}
    \resizebox{\ifdim\width>\columnwidth\columnwidth\else\width\fi}{!}{
\begin{tabular}{l|ccc}
\toprule
Correction model & \shortstack{UTIL test\\\refrev{avg.}} & \shortstack{UTIL dyn.\\\refrev{avg.}} & \shortstack{MILUV test\\\refrev{avg.}} \\
\midrule
Raw & 0.224 & 0.408 & 0.302   \\
Yang~\textit{et~al.}~\cite{yang2025} & 0.140 & 0.278 & 0.378   \\
Tang~\textit{et~al.}~\cite{tang2024} & \textbf{0.076} & 0.269 & 0.945   \\
RF-Plus (ours) & 0.100 & \textbf{0.223} & \textbf{0.194}   \\
\bottomrule
\end{tabular}
}
\vspace{-0.8em}
\end{table}

This experiment evaluates whether closed-loop \symrev{\textcolor{grn}{UWB} measurement correction} improves trajectory estimation under NLOS and multipath. \textcolor{red}{The Raw rows of \tabref{tab:corr_baselines}} compare \methodname{} with UWB-IMU estimator baselines without learned \symrev{correction}; among these, \textcolor{red}{ESKF is the strongest on UTIL and GPTR on MILUV}.
\methodname{} achieves lower RMSE than all evaluated raw baselines, reducing the average RMSE to \textcolor{red}{$0.067\,\mathrm{m}$ on UTIL and $0.381\,\mathrm{m}$ on MILUV}.
Compared with the \textcolor{red}{raw} baseline with the lowest average RMSE \textcolor{red}{on each dataset}, \methodname{} reduces the localization error by \textcolor{red}{$43.7\%$ and $44.1\%$, respectively}.

\symrev{Unlike the baselines, which fuse raw \textcolor{grn}{measurements} under fixed noise assumptions, \methodname{} incorporates the RF-Plus-corrected measurements and their predicted uncertainties into the SR-InEKF measurement update, reducing the effect of unmodeled NLOS bias.}

Notably, \methodname{} performs comparably on \textcolor{red}{the unseen obstacle layout (T1--T3, $0.062\,\mathrm{m}$) and the seen ones (T5, T6, T8, $0.072\,\mathrm{m}$)}, showing no accuracy drop across obstacle configurations\textcolor{red}{, and remains the most accurate on MILUV with unseen anchor constellations}. This is consistent with \symrev{a correction process} that relies on relative anchor geometry and motion rather than absolute obstacle information: RF-Plus learns the geometry-conditioned regularity of NLOS bias (a positive path-delay bias set by the sensor-anchor geometry), which holds \refrev{even} when the obstacle layout \refrev{or anchor configuration} changes.

\begin{figure}[t]
    \centering
    \subfloat[InEKF~~\cite{oursland2024imuuwbinekf}]{\makebox[0.49\columnwidth]{\includegraphics[width=0.4\columnwidth]{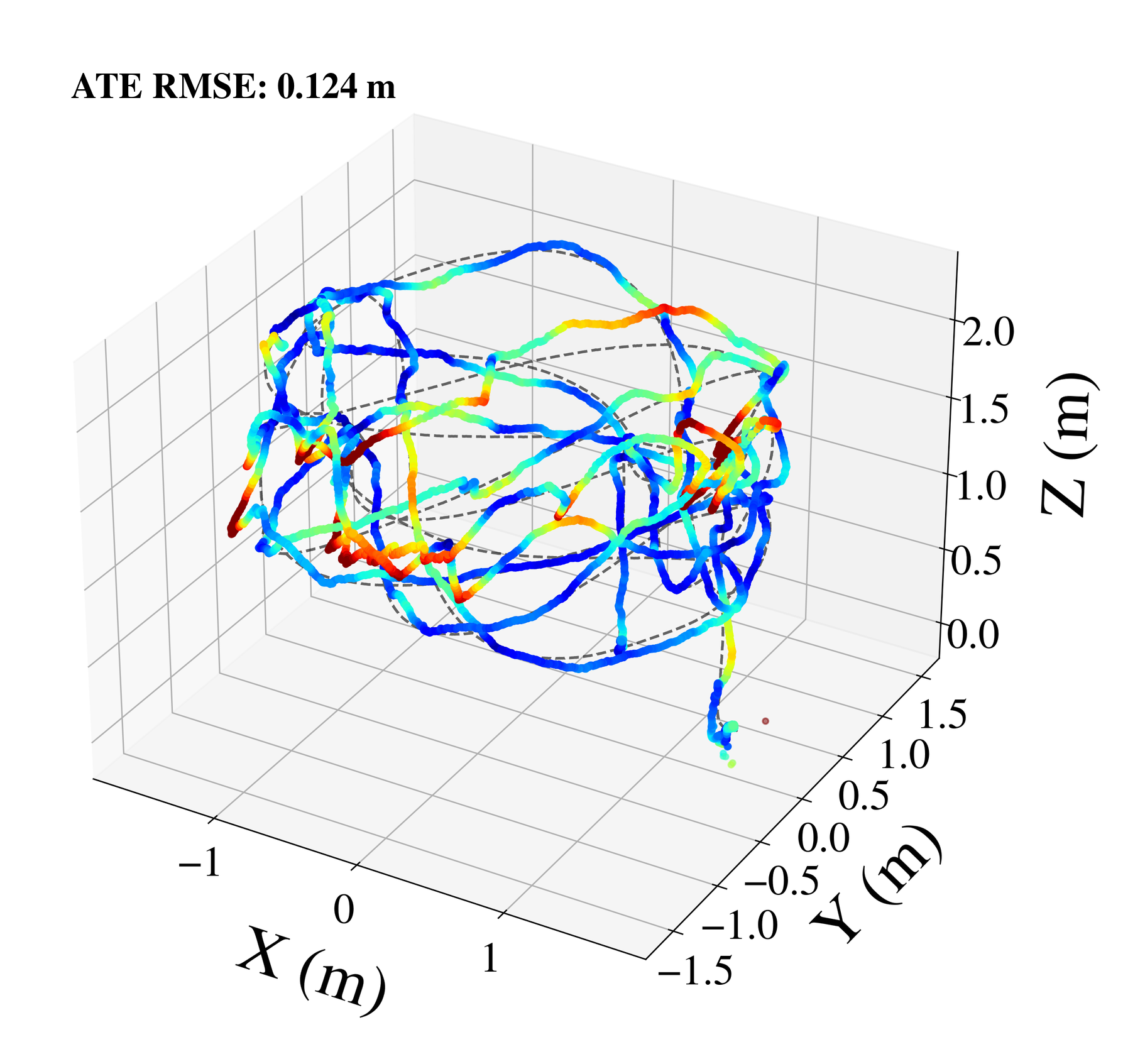}}\label{fig:traj_comp_a}}
    \subfloat[InEKF~~\cite{oursland2024imuuwbinekf} + Tang~\textit{et~al.}~\cite{tang2024}]{\makebox[0.49\columnwidth]{\includegraphics[width=0.4\columnwidth]{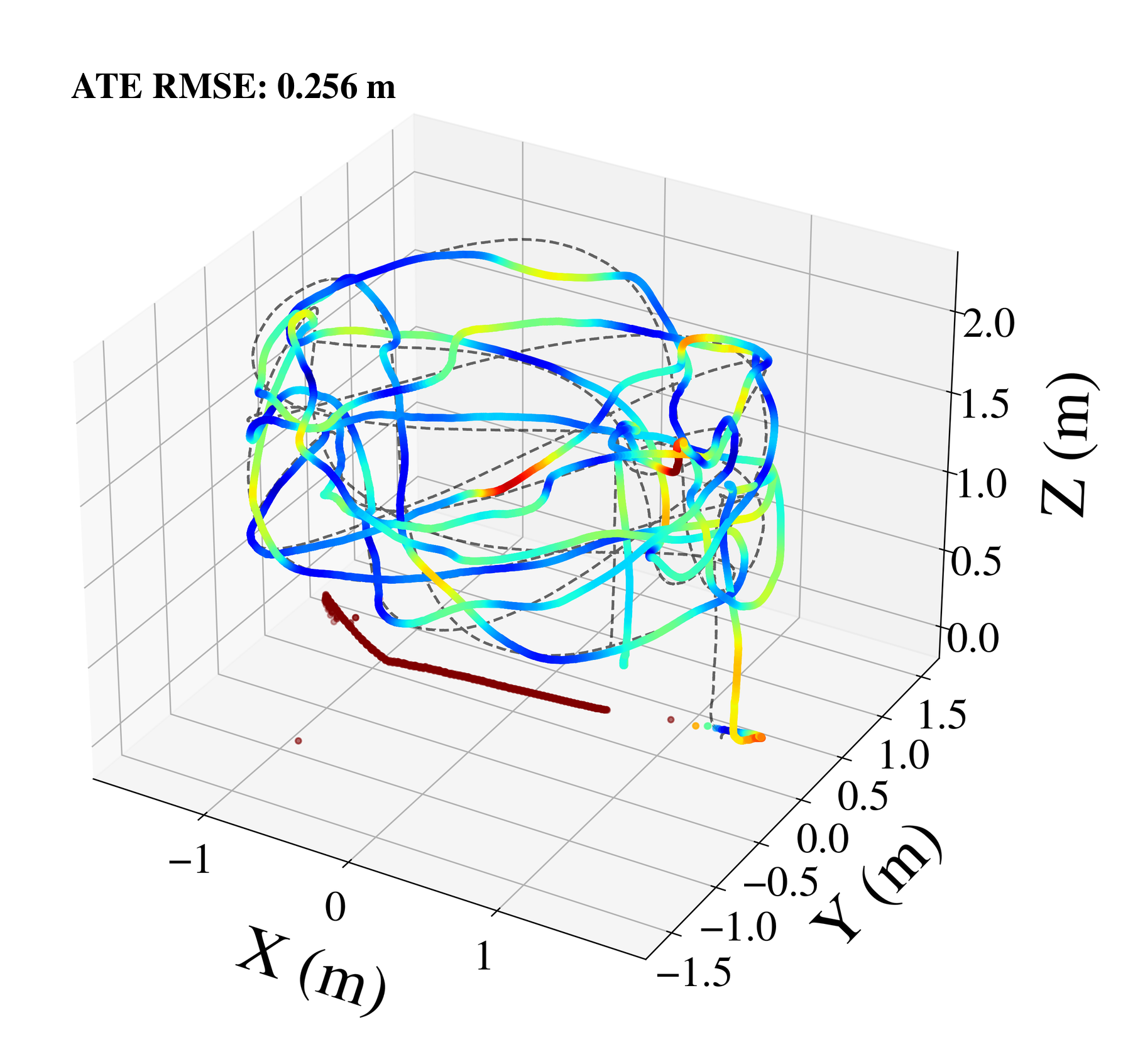}}\label{fig:traj_comp_b}}
    
    \subfloat[InEKF~~\cite{oursland2024imuuwbinekf} + RF-Plus]{\makebox[0.49\columnwidth]{\includegraphics[width=0.4\columnwidth]{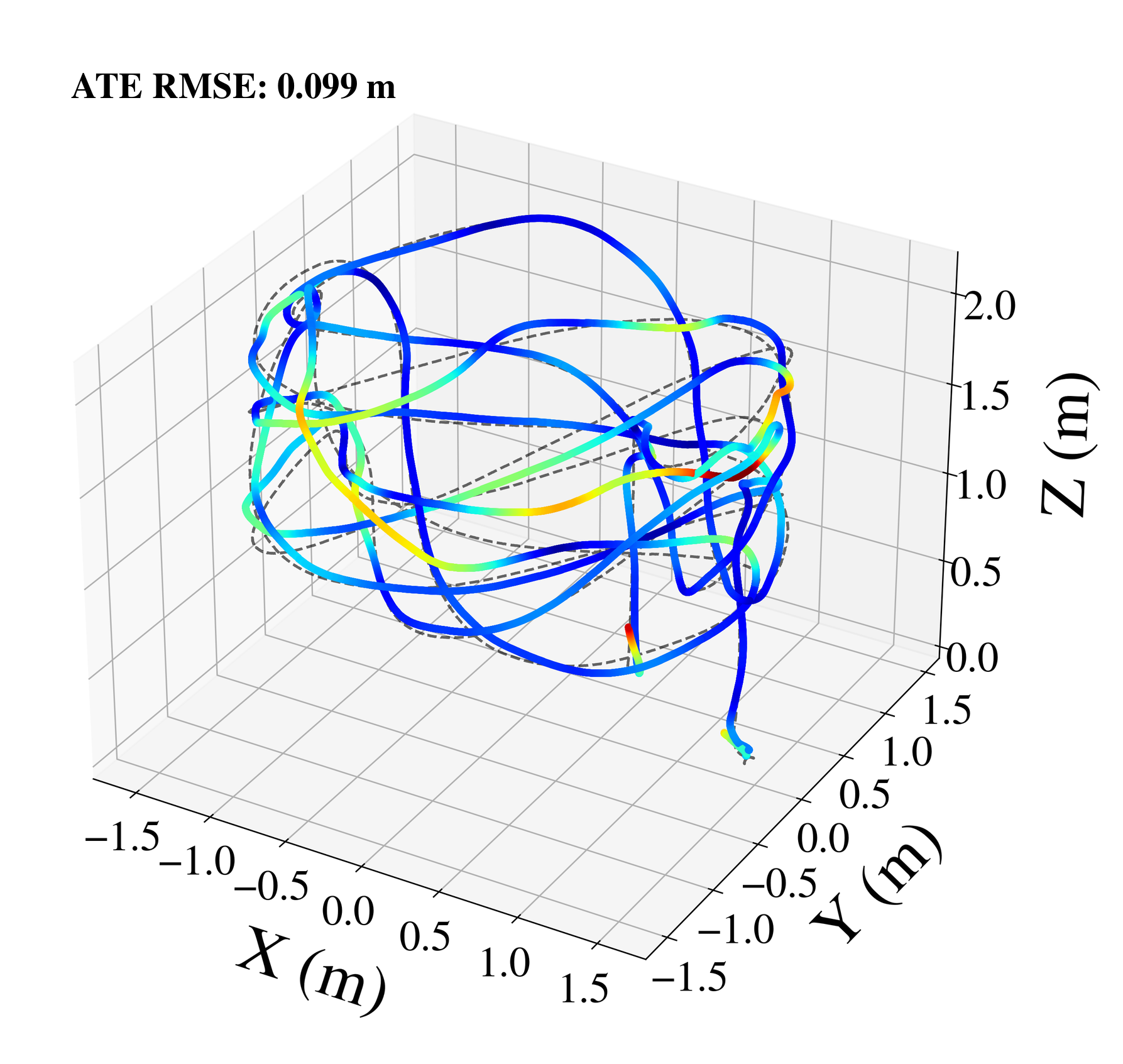}}\label{fig:traj_comp_c}}
    \subfloat[\methodname{}~(ours)]{\makebox[0.49\columnwidth]{\includegraphics[width=0.4\columnwidth]{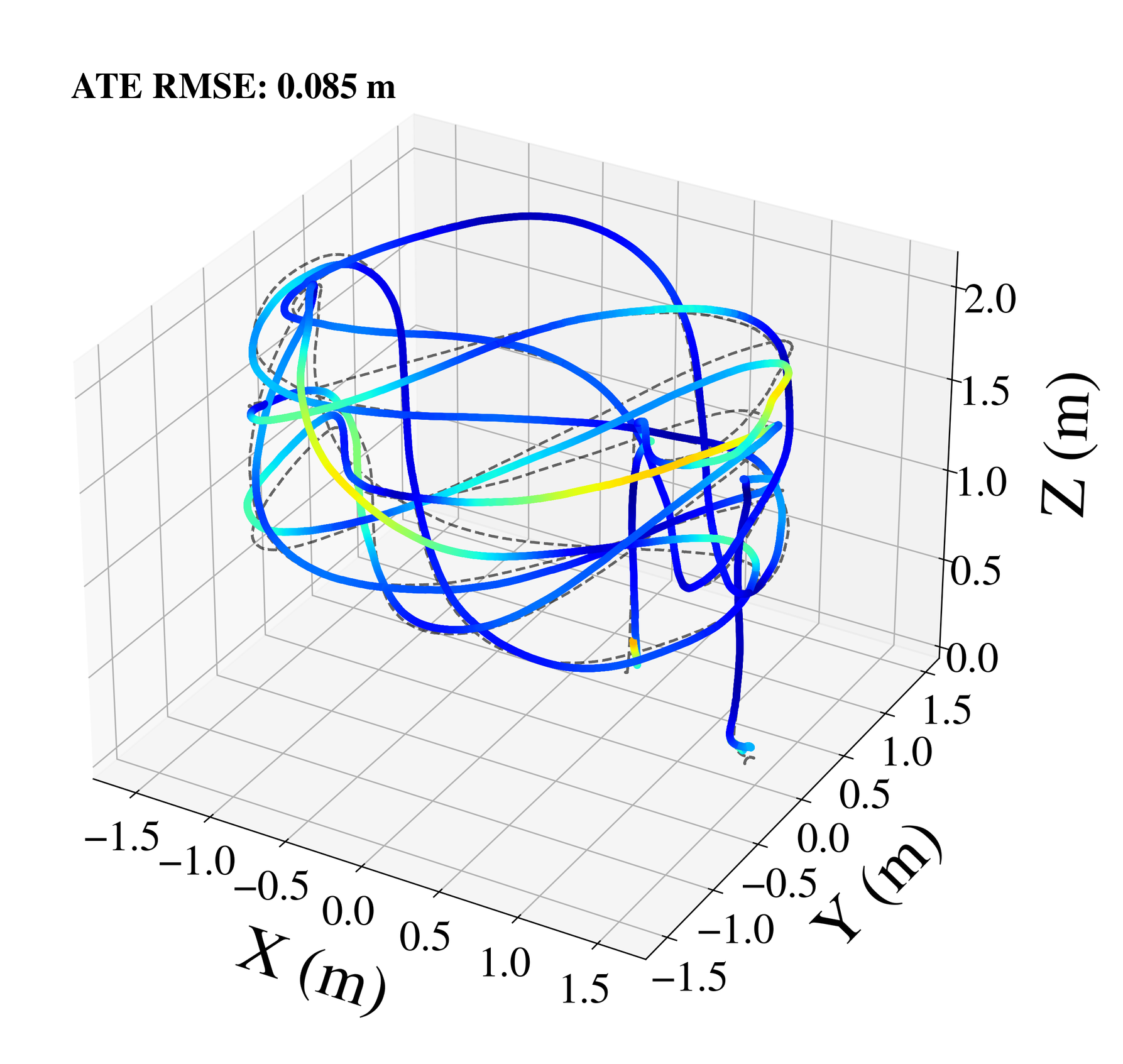}}\label{fig:traj_comp_d}}
    
    \includegraphics[width=0.6\columnwidth]{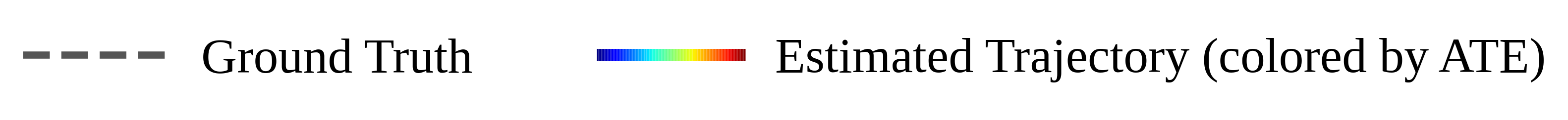}
    
    \caption{
        Trajectory comparison on the challenging T6 sequence of the UTIL dataset~\cite{zhao2024util}.
        Results are shown for   
        \protect\subref{fig:traj_comp_a}~InEKF~\cite{oursland2024imuuwbinekf},
        \protect\subref{fig:traj_comp_b}~InEKF with Tang~\textit{et~al.} \symrev{correction}~\cite{tang2024},
        \protect\subref{fig:traj_comp_c}~InEKF with RF-Plus \symrev{correction},
        and \protect\subref{fig:traj_comp_d}~\methodname{}.
        Estimated trajectories are compared with the ground truth, where redder colors indicate larger trajectory error.
    }
    \label{fig:traj_comparison}
    \vspace{-0.8em}
\end{figure}

\tabref{tab:corr_baselines} combines each \symrev{correction module} with each estimator. RF-Plus gives the lowest error for every estimator \textcolor{red}{on both datasets}: with InEKF, Tang~\textit{et~al.} and Yang~\textit{et~al.} reach \textcolor{red}{$0.233$ and $0.183\,\mathrm{m}$ on UTIL}, whereas RF-Plus reaches \textcolor{red}{$0.080\,\mathrm{m}$}, and integrating it into the full \methodname{} backend (SR-InEKF with fixed-lag RTS smoothing) further reduces this to \textcolor{red}{$0.067\,\mathrm{m}$ ($0.381\,\mathrm{m}$ on MILUV)}.
The cross combinations show both components are necessary: RF-Plus improves every estimator, so its \textcolor{red}{benefit is largely independent of the backend}, while \textcolor{red}{SR-InEKF with Tang~\textit{et~al.} or Yang~\textit{et~al.} reaches only $0.126$ and $0.129\,\mathrm{m}$}. This reflects where each acts: RF-Plus repairs measurements before fusion and transfers across estimators, whereas an estimator cannot recover information a weak module has already lost, which is why \textcolor{red}{SR-InEKF still plateaus at $0.126$--$0.129\,\mathrm{m}$} with open-loop modules. The lowest error therefore requires both an accurate \symrev{correction module} and a smoothing estimator.

\figref{fig:traj_comparison} shows this qualitatively on the unseen T6 trajectory: baseline estimators drift in segments with severe NLOS, whereas \methodname{} stays close to the ground truth throughout.

\textcolor{red}{\textbf{Dynamic obstacles.} On D1--D6, the moving cabinet produces strong NLOS events unseen in training: every raw estimator degrades (best: ESKF, $0.223\,\mathrm{m}$) and the open-loop modules give little relief (Tang~\textit{et~al.} and Yang~\textit{et~al.} even increase it \refrev{on ESKF}). RF-Plus still reduces every estimator's error by \datarev{$23$--$53\%$}, and \methodname{} reaches $0.152\,\mathrm{m}$ ($31.8\%$ below the best raw baseline). GPTR with RF-Plus is slightly lower ($0.142\,\mathrm{m}$) because its batch optimization \refrev{revisits past states in a sliding window}, but at $0.84\,\mathrm{s}$ per $100\,\mathrm{ms}$ frame, roughly $11$ \refrev{times} the $76.7\,\mathrm{ms}$ of the full \methodname{} pipeline, \refrev{which} is far from real time.}

\subsection{\texorpdfstring{\symrev{\textcolor{red}{UWB} Measurement Correction Accuracy}}{UWB Measurement Correction Accuracy}}

We next evaluate \symrev{correction accuracy} directly, defining the \textcolor{red}{measurement} error as the absolute difference between a raw or \symrev{corrected measurement} and the ground-truth \textcolor{red}{TDoA (UTIL) or range (MILUV)} from the \textcolor{red}{motion-capture} pose and anchor geometry. \tabref{tab:tdoa_rmse} reports the corresponding RMSE values \symrev{before and after \textcolor{grn}{measurement} correction, evaluated prior to the SR-InEKF measurement update}.
RF-Plus reduces the \textcolor{red}{measurement} RMSE from \textcolor{red}{$0.224$ to $0.100\,\mathrm{m}$ on UTIL, from $0.408$ to $0.223\,\mathrm{m}$ on the dynamic trials, and from $0.302$ to $0.194\,\mathrm{m}$ on MILUV}.
\textcolor{red}{On UTIL, Tang~\textit{et~al.} attains a lower measurement RMSE than RF-Plus ($0.076$ vs. $0.100\,\mathrm{m}$), yet a lower measurement RMSE does not imply a lower ATE: Tang~\textit{et~al.} provides no uncertainty, so its corrected measurements are fused with a fixed variance, whereas RF-Plus predicts a per-measurement uncertainty that down-weights its residual errors in the update; accordingly, the ATE in \tabref{tab:corr_baselines} is $0.126\,\mathrm{m}$ for SR-InEKF + Tang~\textit{et~al.} but $0.067\,\mathrm{m}$ for \methodname{}. Under dynamic obstacles RF-Plus also has the lowest measurement RMSE ($0.223$ vs. $0.269$ and $0.278\,\mathrm{m}$), and on MILUV, with unseen anchors, Tang~\textit{et~al.} and Yang~\textit{et~al.} increase the error above raw ($0.945$ and $0.378$ vs. $0.302\,\mathrm{m}$).}
The increase \textcolor{red}{on MILUV} is informative: without \textcolor{red}{a state estimate}, an open-loop module \textcolor{red}{is vulnerable to an unseen anchor constellation and} can displace measurements in the wrong direction, so \symrev{measurement correction} without \textcolor{red}{state-conditioned} geometric conditioning can be counterproductive.

Thus, \textcolor{red}{measurement history and anchor geometry alone are} insufficient for sparse \symrev{\textcolor{grn}{measurement} correction} without a geometric state prior. RF-Plus's closed-loop conditioning, providing relative anchor geometry, recent motion, and the current estimate, guides \symrev{corrected measurements} toward geometrically plausible values \symrev{for incorporation into the SR-InEKF measurement update}.


\begin{figure}[t]
    \centering
    \includegraphics[width=0.7\columnwidth]{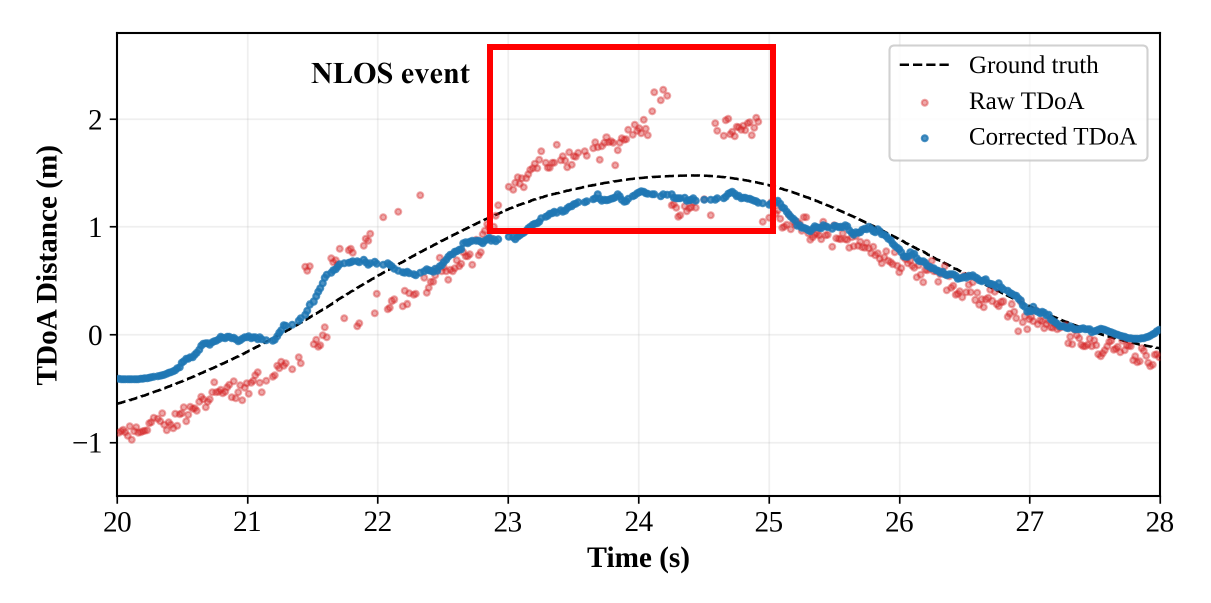}
    \caption{
        RF-Plus \symrev{TDoA correction} example under NLOS events on T6.
        The red rectangle highlights a region in which raw TDoA measurements become inaccurate due to NLOS propagation.
        RF-Plus \symrev{corrects corrupted measurements} toward geometrically plausible values despite large NLOS-induced errors.
    }
    \label{fig:nlos_zoom}
    \vspace{-0.8em}
\end{figure}

\begin{table}[!t]
    \captionsetup{font=footnotesize}
    \centering
    \scriptsize
    \setlength{\tabcolsep}{4pt}
    \renewcommand{\arraystretch}{0.75}
    \caption{
        Ablation study on the proposed estimator-generator framework \textcolor{red}{on the UTIL and MILUV datasets} using ATE RMSE (unit: $\mathrm{m}$).
        Best results are shown in \textbf{bold}.
    }
    \label{tab:ablation}
    \color{red}
    \arrayrulecolor{black}
\begin{tabular}{l|ccc}
\toprule
Method & \shortstack{UTIL test\\\refrev{avg.}} & \shortstack{UTIL dyn.\\\refrev{avg.}} & \shortstack{MILUV test\\\refrev{avg.}} \\
\midrule
SR-InEKF (baseline) & 0.139 & 0.325 & 0.785    \\
SR-InEKF + RF-Plus (open-loop) & 0.113 & 0.247 & 0.572   \\
SR-InEKF + RF-Plus (closed-loop) & 0.099 & 0.236 & 0.544    \\
SR-InEKF + RF-Plus + smoothing & 0.068 & 0.184 & 0.453    \\
\methodname{} (Full) & \textbf{0.067} & \textbf{0.152} & \textbf{0.381}    \\
\bottomrule
\end{tabular}
\vspace{-0.8em}
\end{table}
\begin{table}[!t]
    \captionsetup{font=footnotesize}
    \centering
    \scriptsize
    \setlength{\tabcolsep}{4pt}
    \renewcommand{\arraystretch}{0.75}
    \caption{
        Ablation study on RF-Plus input features \textcolor{red}{on the UTIL and MILUV datasets} using ATE RMSE (unit: $\mathrm{m}$).
        Best results are shown in \textbf{bold}.
    }
    \label{tab:feature_ablation_detailed}
    \color{red}
    \arrayrulecolor{black}
    \resizebox{\ifdim\width>\columnwidth\columnwidth\else\width\fi}{!}{
\begin{tabular}{ccccc|ccc}
\toprule
Hist. & Geom. & Rel. & Pos. & IMU & \shortstack{UTIL test\\\refrev{avg.}} & \shortstack{UTIL dyn.\\\refrev{avg.}} & \shortstack{MILUV test\\\refrev{avg.}} \\
\midrule
\checkmark & \checkmark & \checkmark & \checkmark & \checkmark & \textbf{0.067} & \textbf{0.152} & \textbf{0.381}    \\
\midrule
\xmark & \checkmark & \checkmark & \checkmark & \checkmark & 0.929 & 0.905 & 0.433    \\
\checkmark & \xmark & \checkmark & \checkmark & \checkmark & 0.068 & 0.157 & 0.511    \\
\checkmark & \checkmark & \xmark & \checkmark & \checkmark & 0.901 & 0.909 & 0.403    \\
\checkmark & \checkmark & \checkmark & \xmark & \checkmark & 0.068 & 0.153 & 0.465    \\
\checkmark & \checkmark & \checkmark & \checkmark & \xmark & 0.208 & 0.261 & 0.440    \\
\bottomrule
\end{tabular}
}
\vspace{-0.8em}
\end{table}

\subsection{Ablation Study}

We finally isolate the contribution of each component.

\subsubsection{Effect of Closed-Loop Feedback and Robust Fusion}

\tabref{tab:ablation} shows the effect of closed-loop feedback, smoothed-state conditioning, and uncertainty-adaptive fusion on localization accuracy.
%
%
Every module contributes\textcolor{red}{, and the ordering is the same on all three sets (UTIL test / dynamic / MILUV). Open-loop RF-Plus, trained without state inputs, reduces the SR-InEKF error from $0.139$ / $0.325$ / $0.785\,\mathrm{m}$ to $0.113$ / $0.247$ / $0.572\,\mathrm{m}$; feeding back the instantaneous estimate adds only a marginal improvement ($0.099$ / $0.236$ / $0.544\,\mathrm{m}$), likely because transient estimation errors re-enter the correction context, whereas conditioning on the fixed-lag smoothed state gives the largest single improvement ($0.068$ / $0.184$ / $0.453\,\mathrm{m}$). Student-\emph{t} weighting matters little on the static trials ($0.067\,\mathrm{m}$) but is substantial under dynamic obstacles and unseen anchors ($0.152$ and $0.381\,\mathrm{m}$), where residual correction errors are larger and must be down-weighted}. The smoothed-state conditioning is thus not incidental: it makes closed-loop \symrev{correction} stable.

\figref{fig:nlos_zoom} shows a representative case: during a corrupted interval the raw TDoA deviates from the line-of-sight reference, while RF-Plus \symrev{corrects it} toward geometrically plausible values.

\subsubsection{Effect of RF-Plus Input Features}

\tabref{tab:feature_ablation_detailed} reports a drop-one-out ablation of the context features: Hist.\ (temporal history), Geom.\ (relative anchor geometry), Rel.\ (reliability score~$q_{ij,t}$ and geometric bounds~$[L_{ij,t},H_{ij,t}]$), Pos.\ (\symrev{current predicted position~$\mathbf{p}_{t|t-1}$}), and IMU (inertial measurements~$\mathbf{u}_t$). Reliability and bounds form the single Rel.\ cue since both are derived from per-measurement plausibility signals rather than raw inputs.


\textcolor{red}{On UTIL, removing temporal history or reliability-and-bounds is by far the most damaging ($0.067 \to 0.929$ and $0.901\,\mathrm{m}$ on the static trials, $0.152 \to 0.905$ and $0.909\,\mathrm{m}$ on the dynamic ones), whereas removing any other feature raises the error less severely.} This asymmetry is informative: temporal history lets the model recognize a corruption event as a departure from the recent measurement trend, without which a corrupted value is indistinguishable from a plausible one and \symrev{correction collapses}; a per-measurement feature such as relative geometry still bounds each value on its own, so its removal is damaging but not catastrophic. \textcolor{red}{On MILUV, with unseen anchors, relative geometry matters most ($0.381 \to 0.511\,\mathrm{m}$); the full feature set is the best on all three sets.}

Taken together, these ablations clarify two points. First, the cues that matter most, temporal history and relative geometry, are motion-derived and environment-agnostic rather than tied to a particular obstacle layout: RF-Plus learns how a corrupted measurement departs from plausible motion, not the appearance of a specific environment. This is consistent with the cross-obstacle \textcolor{red}{and cross-constellation} generalization observed earlier, since such motion-derived regularities transfer across the distinct static-obstacle configurations \textcolor{red}{and anchor constellations}. Second, the predicted aleatoric uncertainty is used at fusion time not as a hard LOS/NLOS classifier but as a continuous reliability weight, so a \symrev{corrected value} that still carries residual bias contributes partial geometric information while its update strength is attenuated during large-residual events. Combined with smoothed-state feedback, this keeps the estimator-generator loop robust under sustained NLOS while still exploiting corrupted measurements that pure rejection would waste.


\FloatBarrier

\section{Conclusion}

We \refrev{proposed} \methodname{}, a posterior-aware UWB-IMU localization framework for NLOS or multipath conditions that couples RF-Plus with an SR-InEKF and fixed-lag RTS smoother\refrev{. The} \symrev{corrected \textcolor{grn}{UWB} measurements} are guided by state-conditioned geometric context before fusion. On the UTIL \textcolor{red}{and MILUV test sets}, it achieve\refrev{d} \textcolor{red}{average ATE RMSEs of $0.067$ and $0.381\,\mathrm{m}$ ($0.152\,\mathrm{m}$ under dynamic obstacles)}, improving over the compared filtering and \symrev{correction baselines} \textcolor{red}{in most cases}; \textcolor{red}{it generalizes to unseen static and dynamic obstacles and to unseen anchor constellations}, as its geometry-conditioned \symrev{correction process} captures corruption regularities that transfer across \textcolor{red}{them}. Ablations confirm that smoothed-state conditioning and Student-\emph{t} weighting stabilize the estimator-generator cycle. Despite these encouraging results, there is further space for improvement: the current study assumes known, fixed anchors, and future work will extend to online anchor calibration and longer missions.

\bibliographystyle{IEEEtran}
\bibliography{./reference.bib}

\end{document}